\documentclass[11pt]{fairmeta_ptmo}

\usepackage[utf8]{inputenc} 
\usepackage[T1]{fontenc}    
\usepackage{hyperref}       
\usepackage{url}            
\usepackage{booktabs}       
\usepackage{amsfonts}       
\usepackage{nicefrac}       
\usepackage{microtype}      

\usepackage{threeparttable}
\usepackage{arydshln}
\usepackage{booktabs}
\usepackage{times}
\usepackage{epsfig}
\usepackage{graphicx}
\usepackage{amsmath}
\usepackage{amssymb}
\usepackage[english]{babel}
\usepackage{pdfrender}
\usepackage{mathtools}
\usepackage{enumerate}
\usepackage{subcaption}
\usepackage{makecell}
\usepackage{comment}
\usepackage{caption}
\usepackage{subcaption}
\usepackage{enumitem}
\usepackage{amsthm}
\usepackage{bm}
\usepackage{siunitx,tabularx,ragged2e} 
\usepackage{float}
\usepackage{pifont}
\usepackage{soul}
\usepackage{epstopdf}
\usepackage{blindtext}
\usepackage{fancyvrb}
\usepackage{multirow, booktabs}
\usepackage{cleveref}
\usepackage{hhline}
\usepackage{textcomp}
\usepackage{MnSymbol}
\usepackage{amssymb,fge}
\usepackage{setspace}
\usepackage{subcaption}
\usepackage{bbding}
\usepackage{hhline}
\usepackage{booktabs}
\usepackage{amssymb} 
\usepackage{makecell}
\usepackage{wrapfig}
\usepackage[dvipsnames,table]{xcolor}
\usepackage[most]{tcolorbox}
\usepackage{cleveref}
\usepackage{algorithm}
\usepackage{algpseudocode}

\usepackage{pifont}

\newcommand{\M}{\mathcal{M}}
\newcommand{\G}{\mathcal{G}}

\newcommand{\algacro}{PTMO}

\theoremstyle{plain}
\newtheorem{theorem}{Theorem}[section]

\theoremstyle{definition}
\newtheorem{definition}[theorem]{Definition}

\title{\algacro:
Enable Neural Network for Elastic Matryoshka Inference at Low-Cost
}

\author{Tianyi Chen, Christina Huang, Jiachen Sun, Anil Ramakrishna, Daqi Sun, Kevin Huang, Zhou Fang, Baekjin Kim, Mingfu Liang, Feng Qi, Zaiwei Zhang, Yanhui Guo, Dian Yu, Yufei Li, Yavuz Yetim, Gaoxiang Liu, Jean-Pascal Billaud, Sandeep Pandey, Frank Shyu, Xi Liu, Luke Simon}

\affiliation{Meta AI}

\abstract{
Elastic Matryoshka inference allows a single deep neural network to activate subnetworks of different widths in a nested manner to accommodate varying serving budgets. However, constructing such nested networks typically requires costly specialized training. We introduce Post-Training Matryoshka Optimization (\algacro{}), a framework that reparameterizes pretrained neural networks into Matryoshka-friendly representations without additional training. \algacro{} comprises three dedicated algorithmic components: (i) identifying and partitioning the network variables into groups that admit function-preserving permutations or orthogonal transformations (MPIGs); (ii) applying composed importance-based transformation to MPIGs; and (iii) allocating heterogeneous widths across MPIGs via budget orchestration to construct nested subnetworks for multiple serving budgets. \algacro{} supports two complementary use cases. When the resulting subnetworks have meet the desired quality targets, they can be used directly for nested-width inference. When further adaptation is needed, \algacro{} provides a favorable initialization to accelerate the convergence of Matryoshka-aware training (MAT). Evaluations of convolutional networks, vision-language models, large language models, and diffusion language models across diverse applications, including generative recommendation, image classification, and common-sense reasoning, demonstrate the generality and efficacy of \algacro{}.
}

\date{\today}

\begin{document}
\maketitle

\section{Introduction}\label{sec:introduction}

Deep neural networks (DNNs), such as large language models (LLMs)~\citep{touvron2023llama,dubey2024llama,achiam2023gpt}, are costly to deploy, while the available serving capacity often varies with traffic loads and devices. Static compression, e.g., structured pruning~\citep{chen2021only, chen2023otov2,ashkboos2024slicegptcompresslargelanguage,qu2025automatic}, but cannot adapt to increased serving capacity by restoring larger subnetworks to improve response quality. Matryoshka inference~\citep{kusupati2022matryoshka,devvrit2024matformer,cai2025llamaflex,gemma_3n_2025} has thus emerged as a promising direction, where a single model nests subnetworks of different widths that can be switched on the fly. Unlike sparse activation~\citep{liu2024trainingfreeactivationsparsitylarge,lee2024catscontextuallyawarethresholdingsparsity,chen2026wina}, which selects scattered neurons, Matryoshka inference stores the important neurons at the leading indices. Each subnetwork is a contiguous prefix that dense kernels execute directly, making speedup easier to realize and more hardware-friendly.

However, converting a pretrained DNN into a Matryoshka model is non-trivial, since standard training does not force the important neurons to be stored at the leading indices. Matryoshka-aware training (MAT)~\citep{kusupati2022matryoshka,devvrit2024matformer,cai2025llamaflex} is the common remedy, which jointly optimizes the nested subnetworks. However, MAT has apparent limitations. First, it requires a specialized training procedure that is considerably more costly than standard training, since multiple subnetworks are optimized simultaneously. Second, its efficacy is easily limited by the availability of the original training recipe, since the training of many modern models is multi-stage and sometimes even not transparent, e.g., with undisclosed data and hyperparameters.

\begin{figure*}[t]
    \centering
    \includegraphics[width=\linewidth]{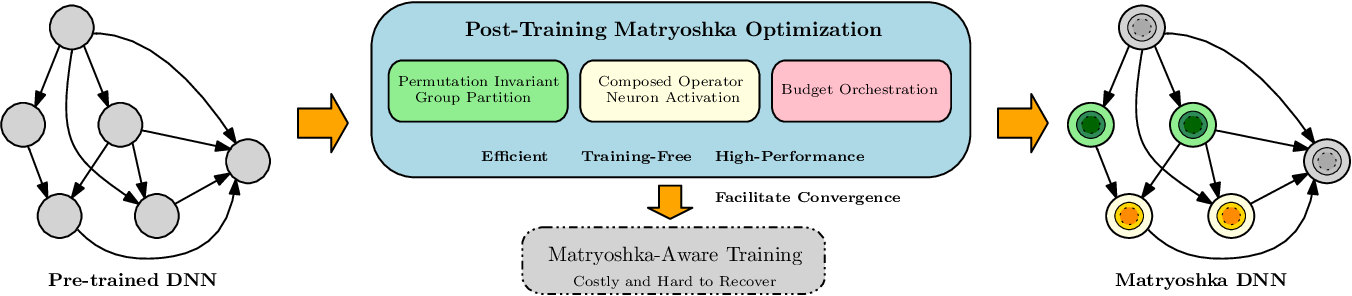}
    \caption{\textbf{Overview of \algacro{}.} \algacro{} equips with three dedicated algorithmic components. Permutation-invariant-group partitions the variables of DNN into groups satisfying function-preservation upon permutation or orthogonal transformation. Composed neuron activation determines favorable permutation and orthogonal transformation. Budget Orchestration determines heterogeneous budget across each group upon the knowledge distribution. \algacro{} can also facilitate the convergence of Matryoshka-aware-training and boost its performance. }
    \label{fig:placeholder}
    \vspace{-1em}
\end{figure*}

\begin{wrapfigure}{r}{0.5\linewidth}
\vspace{-1em}
\centering
\includegraphics[width=0.95\linewidth]{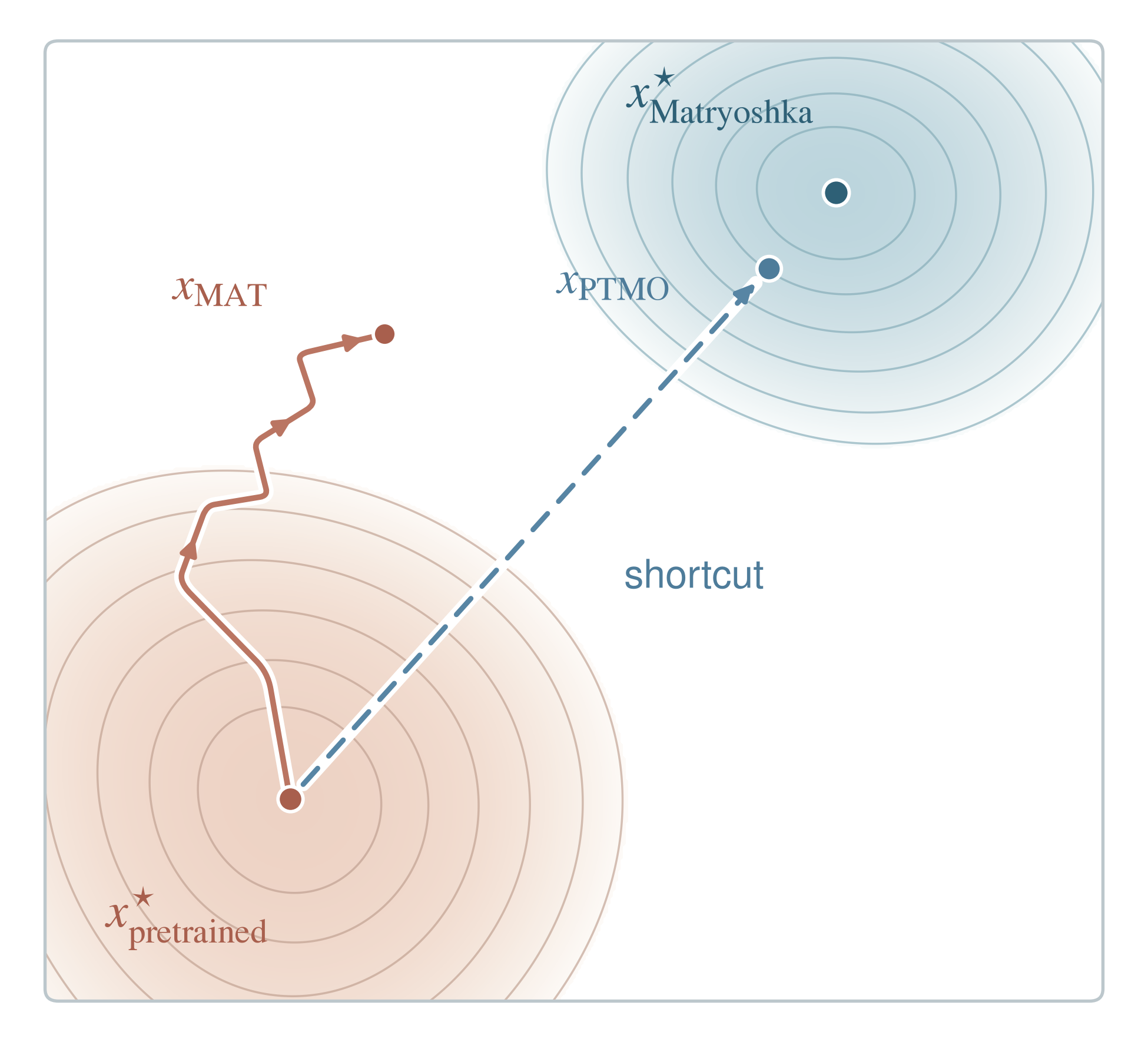}
\caption{\algacro{} significantly facilitates MAT by providing an analytical shortcut to produce a starting point near the Matryoshka optima.}
\label{fig:mat_convergence}
\vspace{-1em}
\end{wrapfigure}
To address these issues, we propose {\textbf{Post-Training Matryoshka Optimization}} (\algacro{}), which converts a pretrained DNN into a Matryoshka model without additional training. \algacro{} contains several dedicated algorithmic designs. As illustrated in \autoref{fig:placeholder}, \algacro{} first partitions the pretrained network into \textbf{minimally permutation-invariant groups (MPIGs)}, whose computations are preserved under permutations or even orthogonal transformations. It then performs \textbf{composed neuron activation (CNA)} to reorder or rotate each MPIG, so that its important contributions occupy their leading coordinates. Noticeably, CNA also extends beyond the existing single-layer neuron activation paradigm~\citep{chen2026wina} towards the composed operator regime. Finally, \textbf{budget orchestration} allocates heterogeneous capacities across MPIGs to produce nested subnetworks under multiple budgets. \algacro{} exactly preserves the full-width computation, requires only a small calibration set, and applies to CNNs and transformers in a generic manner. Moreover, \algacro{} can optionally serve as an initialization to substantially accelerate and boost MAT when higher quality is needed for the nested subnetworks.

Our main contributions are summarized as follows.

\begin{itemize}
\item \textbf{Algorithmic Design.} We propose \algacro{}, which partitions a pretrained DNN into MPIGs that admit function-preserving permutations or orthogonal transformations, constructs importance orderings and PCA bases for MPIGs via composed neuron activation (CNA) to place important units in the leading coordinates, and allocates heterogeneous widths via budget orchestration.
\item \textbf{Broad Applicability in a Training-Free Manner.} \algacro{} requires only a small calibration set, preserves the full-capacity computation, and applies generically to CNNs, vision transformers, large language models and diffusion language models. It can also serve as a favorable initialization to accelerate and boost MAT.
\item \textbf{Numerical Experiments.}
Experiments over a variety of model architectures and applications such as image classification, image-text retrieval, generative recommendation, and common-sense reasoning well demonstrate the efficacy and generality of~\algacro{}.
\end{itemize}

\section{Related Works}\label{sec:related_works}

\textbf{DNN pruning} removes redundant parameters or structures to reduce model size and inference cost.
Structured pruning removes entire filters, channels, or heads based on redundancy identified through sparsity regularization~\citep{wen2016learning,lin2019toward}, importance ranking~\citep{li2016pruning,luo2017thinet}, Bayesian inference~\citep{zhou2019accelerate}, or reinforcement learning~\citep{he2018amc}.
Because DNN components are coupled by network topology, pruning them independently can easily violate cross-layer dependencies. OTO~\citep{chen2021only,chen2023otov2,chen2023otov3,qu2025automatic} and DepGraph~\citep{fang2023depgraph} account for these dependencies and identify parameter groups that must be pruned together to keep the compressed network structurally valid.
However, static pruning typically produces a fixed-size model for a specified resource budget~\citep{wen2016learning,lin2019toward,he2018amc,luo2017thinet}, which cannot recover removed capacity when more resources become available. In contrast, \algacro{} reorganizes a pretrained network into a family of nested prefix subnetworks, enabling elastic inference to adapt to varying serving capacity.
\vspace{1em}

\noindent
\textbf{Neuron activation} can be viewed as \emph{dynamic pruning}. It retains model parameters but activates an input-dependent subset of neurons or experts, rather than removing them permanently. Learned routing methods, such as sparsely gated mixture-of-experts~\citep{shazeer2017outrageously} and Switch Transformers~\citep{fedus2022switch}, select an entire layer as an expert for each input. At the neuron level, CATS~\citep{lee2024catscontextuallyawarethresholdingsparsity} applies activation thresholding within gated MLPs, TEAL~\citep{liu2025trainingfreeactivationsparsitylarge} uses magnitude-based activation sparsity across layers, and R-Sparse~\citep{zhang2025r} incorporates rank-aware selection. WINA~\citep{chen2026wina} additionally accounts for downstream influence and weight information. However, neuron-level gating often selects scattered, input-dependent indices instead of contiguous computation blocks. These unstructured index patterns are typically not aligned with dense hardware kernels. They incur irregular memory accesses and indexing overhead, making practical speedups difficult to realize without significant sparse-kernel support.

\noindent
\textbf{Matryoshka DNNs} construct a set of nested sub-networks, allowing a single model to serve different compute budgets. Unlike static pruning, they retain larger subnetworks for higher serving budgets. Unlike neuron-level activation, they select contiguous prefixes rather than scattered indices, enabling favorable execution with dense kernels. Matryoshka Representation Learning (MRL)~\citep{kusupati2022matryoshka} introduces coarse-to-fine embedding prefixes. MatFormer~\citep{devvrit2024matformer} extends nesting to Transformer feed-forward blocks, jointly training multiple widths and combining layer-wise granularities through Matryoshka-Aware-Training (MAT). MatMamba~\citep{shukla2024matmamba} nests dimensions within Mamba2 blocks for elastic language and vision inference. LLaMaFlex~\citep{cai2025llamaflex} supports weight-shared width and depth variation through continued training and a learned router. Gemma 3N~\citep{gemma_3n_2025} adopts MatFormer-style nesting in deployed open-weight models. MatMLA~\citep{anonymousMatMLA} further nests attention-head budgets within multi-head latent attention while retaining a shared, fixed-format latent KV cache. However, these approaches typically require specialized training to learn useful nested subnetworks, introducing additional optimization cost and dependence on suitable training data and recipes. Jointly optimizing multiple widths can also complicate convergence. These requirements make low-cost conversion of existing pretrained DNNs challenging. \algacro{} addresses this conversion problem by reorganizing pretrained parameters into nested prefixes through function-preserving MPIG transformations, calibration-based ordering, and heterogeneous budget allocation, without additional training.

\noindent
\textbf{Difference of \algacro{}} from the existing regimes comes from the following perspectives. First, \algacro{} introduces permutation-invariant dependency, which groups the neurons that are computationally invariant upon permutation, fundamentally different from the pruning dependency in~\citep{chen2023otov2} and the rotation preservation in the embedding residual path of transformer in~\citep{ashkboos2024slicegptcompresslargelanguage}. Second, rather than a single-layer-wise neuron activation, \algacro{} introduces composed neuron activation, which gates the neurons in a structured manner within permutational invariant groups. Third, \algacro{} considerably accelerates Matryoshka-aware-training upon a favorable initialization, which was not revealed in the past.

\section{Overview}\label{sec:overview}

As outlined in Algorithm~\ref{alg:main.outline}, \algacro{} converts a pretrained model $\mathcal{M}$ into a Matryoshka-friendly model in three stages. First, {\textbf{MPIGs partitioning}} structurally groups the variables $\bm{x}$ of $\mathcal{M}$ into minimal permutation-invariant groups (MPIGs) $\mathcal{G}$, whose computations are preserved under permutation or even orthogonal transformations. Second, {\textbf{composed neuron activation}} uses a calibration set $\mathcal{D}$ to construct permutations or orthogonal bases that place important contributions of $\mathcal{G}$ in leading coordinates. Third, {\textbf{budget orchestration}} assigns heterogeneous retained widths to the groups $\mathcal{G}$ according to the target Matryoshka configuration $\mathcal{C}$, producing nested subnetworks for different serving budgets. The transformed full-width model preserves the original computation, while reduced-width models retain the corresponding prefixes. Matryoshka-aware training (MAT) can optionally refine the converted model when further recovery is needed.

\begin{algorithm}[t]
    \caption{Outline of \algacro{}.}
    \label{alg:main.outline}
    \begin{algorithmic}[1]
        \State \textbf{Input.} Pretrained model $\M$, calibration set $\mathcal{D}$, and Matryoshka configuration $C$.
        \State \textbf{MPIG partition.} Identify groups $\G$ and their admissible permutation and orthogonal transformation families in the pretrained model $\mathcal{M}$.
        \State \textbf{Composed neuron activation.} Compute importance-informed permutations and orthogonal bases using $\mathcal{D}$ and composed .
        \State \textbf{Budget orchestration.} Assign nested, heterogeneous group widths under $C$.
        \State \textbf{Output.} Reparameterized Matryoshka model $\M^*$ with nested serving profiles.
    \end{algorithmic}
\end{algorithm}

\section{Permutation-Invariant Groups}\label{sec:permutation_invariant_group}

Given a pretrained DNN $\mathcal{M}$, its weights typically do not follow a Matryoshka structure, i.e., the important neurons are not stored at the leading indices. A potential remedy is to permute the neurons in each layer so that the important ones appear in prefix order. However, due to the complex topological structures of DNNs and the distinct roles of their operators, directly permuting each layer independently typically causes a significant computational shift and fails to preserve the functionality of the DNN. To address this issue, we introduce the concept of \emph{(minimally) permutation-invariant groups}-(M)PIGs, which characterize groups of neurons that need to be permuted together due to the cross-layer dependencies in DNNs.

\begin{definition}
Given a DNN $\mathcal{M}$, a group of variables $g$ is called a permutation-invariant group (PIG) if and only if, there exists one permutation $\mathcal{P}$ such that applying $\mathcal{P}$ to $g$ preserve the functionality of $\mathcal{M}$, i.e.,
\begin{equation}
\mathcal{M}\big([\bm{w}]_{\mathcal{I}/g}, \mathcal{P}([\bm{w}]_g)\big) = \mathcal{M}(\bm{w}),
\end{equation}
where $\mathcal{I}$ denotes the index set of all variables in $\mathcal{M}$. A PIG that cannot be decomposed into multiple PIGs is called a minimally permutation-invariant group (MPIG).
\end{definition}

\noindent
MPIGs widely exist in modern DNNs. In the following, we detail how MPIGs are formed in convolutional neural networks (CNNs) and transformers, including modern LLMs.

\subsection{MPIG in CNN}\label{sec:mpig_cnn}

\begin{figure}[h]
\centering
\includegraphics[width=\linewidth]{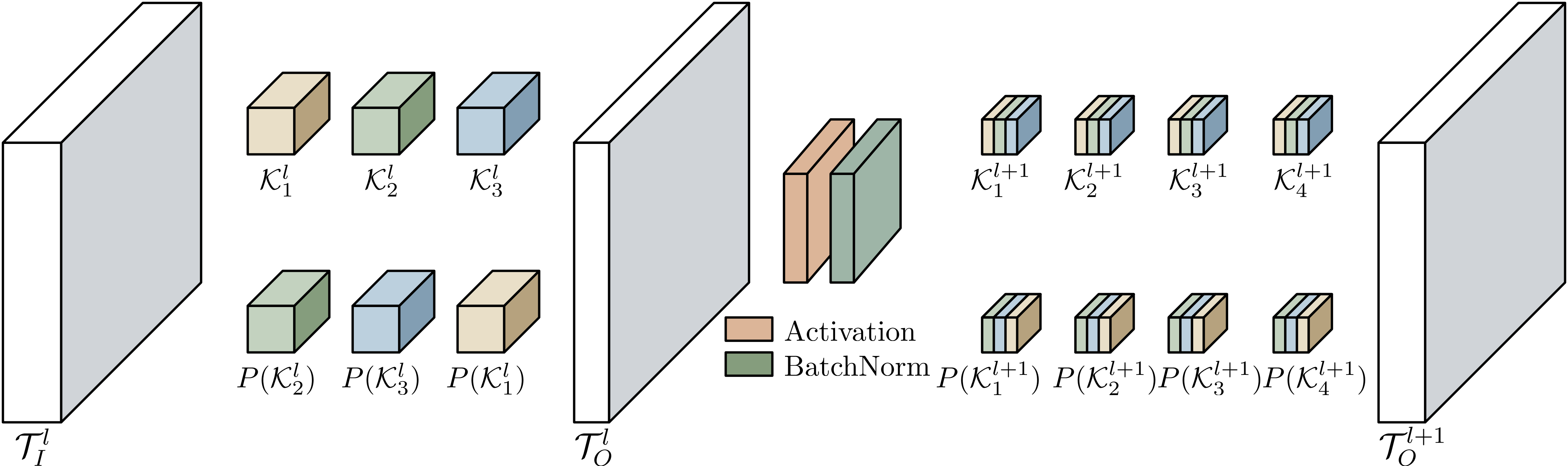}
\caption{A CNN MPIG: output filters, channel-wise normalization parameters and statistics, and downstream input-channel slices follow a consistent channel permutation.}
\label{fig:mpig_cnn}
\end{figure}

\textbf{Sequential Operator.} At the $l$th layer, consider a common \texttt{Conv-BatchNorm-ReLU-Conv} chain
\begin{equation}\label{eq:conv_bn_relu_conv_chain}
\begin{aligned}
    \mathcal{T}^{l}_O&=\operatorname{ReLU}\!\left(
        \operatorname{BN}(\mathcal{K}^l\otimes \mathcal{T}_I^{l}+\bm{b}^l)\right),\\
    \mathcal{T}^{l+1}_O&=\mathcal{K}^{l+1}\otimes \mathcal{T}^{l}_O+\bm{b}^{l+1},
\end{aligned}
\end{equation}
where $\otimes$ denotes convolution, $\mathcal{T}_I$ is the input tensor, and $\mathcal{K}$ is the 4-d kernel tensor in $\mathbb{R}^{C_\text{out}^l\times C_\text{in}^l\times k\times k}$ with kernel size $k\in\mathbb{Z}^+$. We have the perspective that this structure serves as permutation-invariant. In particular, given one  channel-wise permutation $P$, the following reindexing preserves the function of \autoref{eq:conv_bn_relu_conv_chain},
\begin{equation}
\begin{aligned}
\mathcal{T}^{l+1}_O&=P(\mathcal{K}^{l+1}; \text{in})\otimes\operatorname{ReLU}\!\left(
        \operatorname{BN}(P(\mathcal{K}^l; \text{out})\otimes \mathcal{T}_I^{l}+P(\bm{b}^l))\right)\\
        &+P(\bm{b}^{l+1}),
\end{aligned}
\end{equation}
where the permutation $P$ reorders
\begin{equation}
\begin{aligned}
P(\mathcal{K}^l; \text{out})&\to \mathcal{K}^l[P(C_{out}^l),:,:,:],\\
P(\mathcal{K}^{l+1}; \text{in})&\to \mathcal{K}^{l+1}[:,P(C_{in}^{l+1}),:,:].\\
\end{aligned}
\end{equation}
Permutation $P$ also re-indexes bias terms $\bm{b}$ including the affine parameters and running statistic in BatchNorm together upon the same order (as shown in~\autoref{fig:mpig_cnn}). Such permutation does not alter output and preserve computation of the full DNN.

\noindent
\textbf{Residual Connection.} The output channels of the residual connected convolutions need to be permuted together, since an element-wise addition requires their channels to be aligned. Consequently, the MPIG consists of the corresponding kernels of all convolutions feeding into the summation, together with the input channels of the subsequent convolution that consumes the summed output. Permuting any of them independently would misalign the summed features and alter the DNN functionality.

\subsection{MPIG in MLP of Transformer}\label{sec:mpig_transformer}

\begin{wrapfigure}{r}{0.48\linewidth}
\centering
\vspace{-2em}
\includegraphics[width=\linewidth]{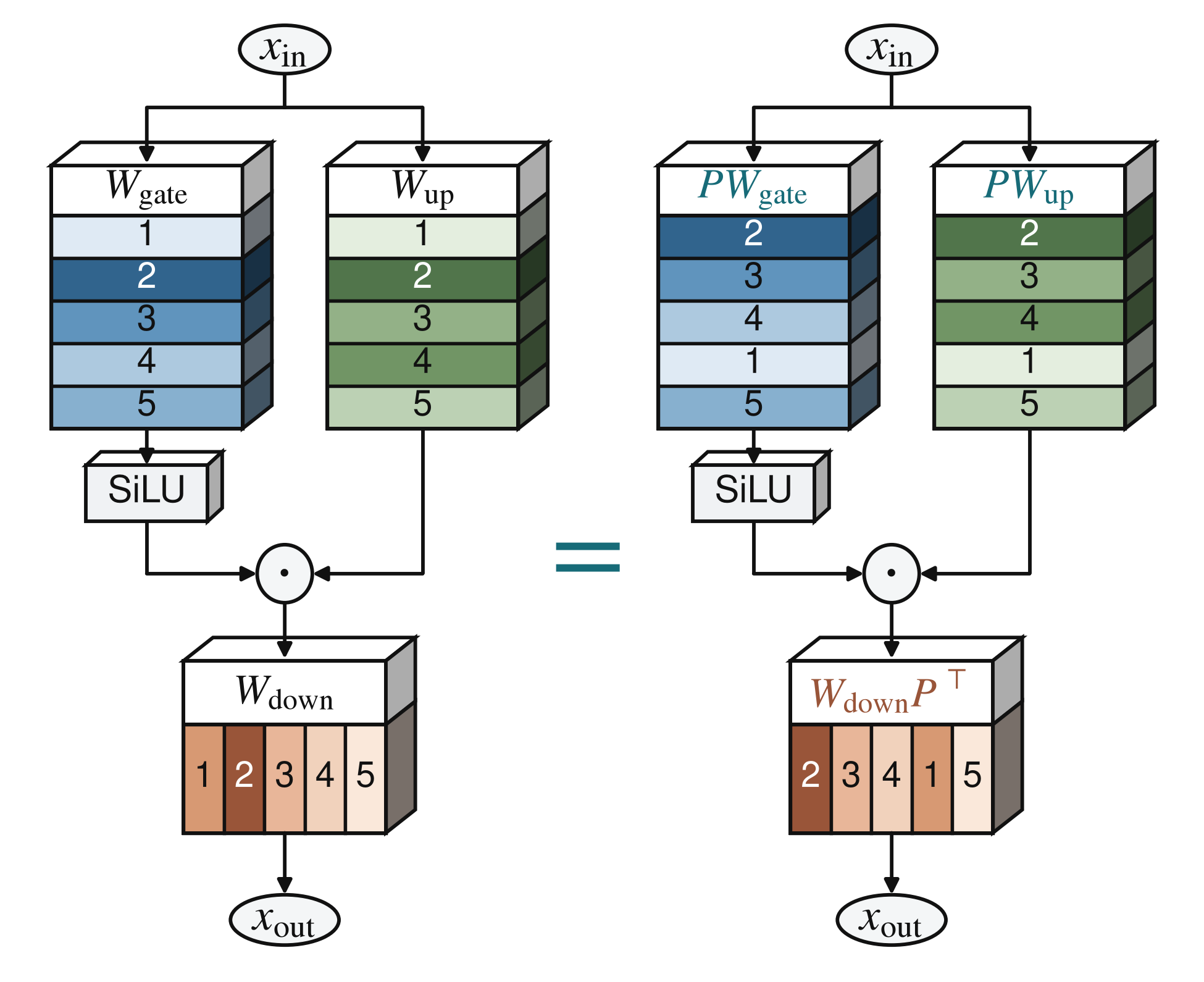}
\vspace{-1.5em}
\caption{A SwiGLU MLP MPIG: matching gate/up rows and down-projection columns must be permuted together to preserve composed computation.}
\vspace{-1em}
\label{fig:mpig_mlp}
\end{wrapfigure}
Consider a SwiGLU MLP, which is widely used in transformers. Its output are computed by
\begin{equation}
\bm{x}_\text{out}=W_{\mathrm{down}}\operatorname{SiLU}(W_{\mathrm{gate}}\bm{x}_\text{in})\odot(W_{\mathrm{up}}\bm{x}_\text{in}).
\end{equation}
Let $P$ permute the neurons in a 2D matrix row-wisely. Then $P^\top$ permutes its columns. We have that
\begin{equation}
\bm{x}_\text{out}=W_{\mathrm{down}}P^\top\operatorname{SiLU}(PW_{\mathrm{gate}}\bm{x}_\text{in})\odot(PW_{\mathrm{up}}\bm{x}_\text{in}).
\end{equation}
Thus an intermediate-neuron MPIG couples the rows of $W_{\mathrm{gate}}$ and $W_{\mathrm{up}}$ with the columns of $W_{\mathrm{down}}$ (\autoref{fig:mpig_mlp}). Permuting only one of the two input branches generally breaks their element-wise correspondence. Corresponding biases, if present, are permuted with the same neuron index.
\vspace{1em}

\subsection{MPIG in Self-Attention of Transformer}\label{sec:mpig_self_attn}

Consider a multi-head self-attention layer with $H$ heads of dimension $d_h$. For the $h$th head, the query, key, and value of the $t$th token are $\bm{q}_t^{(h)}=W_Q^{(h)}\bm{x}_t$, $\bm{k}_t^{(h)}=W_K^{(h)}\bm{x}_t$, and $\bm{v}_t^{(h)}=W_V^{(h)}\bm{x}_t$, where $W_Q^{(h)},W_K^{(h)},W_V^{(h)}\in\mathbb{R}^{d_h\times d}$ are the row blocks of $W_Q,W_K,W_V$ for the $h$th head. The output of the $t$th token is
\begin{equation}
\bm{x}_{\text{out},t}=\sum_{h=1}^{H}W_O^{(h)}\sum_{t'}a_{tt'}^{(h)}\bm{v}_{t'}^{(h)},\ \ a_{tt'}^{(h)}=\operatorname{softmax}_{t'}\!\Big(\frac{\bm{q}_t^{(h)\top}\bm{k}_{t'}^{(h)}}{\sqrt{d_h}}\Big),
\end{equation}
where $W_O^{(h)}$ is the column block of $W_O$ for the $h$th head.

\noindent
\textbf{Query and Key.} Let $P\in\mathbb{R}^{d_h\times d_h}$ permute rows of $W_Q^{(h)}$ and $W_K^{(h)}$ simultaneously. Since the permutaton matrix satisfies $P^\top P=I$, we have
\begin{equation}
(PW_Q^{(h)}\bm{x}_t)^\top(PW_K^{(h)}\bm{x}_{t'})=\bm{q}_t^{(h)\top}\bm{k}_{t'}^{(h)},
\end{equation}
so the attention scores are preserved. Thus an MPIG couples the matching rows of $W_Q^{(h)}$ and $W_K^{(h)}$, while permuting only one of them breaks their inner-product correspondence.

Such a permutation must stay within a head, since moving a dimension across heads changes the softmax normalization. For grouped-query attention (GQA), where one key head is shared by several query heads, the MPIG further includes the matching rows of all query heads in the group. Moreover, rotary position embedding (RoPE), widely used in modern LLMs, rotates each pair of query/key dimensions with an index-dependent frequency, so the minimal unit becomes a complete rotary pair, which must be permuted together with its frequency to preserve the positional encoding.

\begin{figure}[h]
    \centering
    \includegraphics[width=\linewidth]{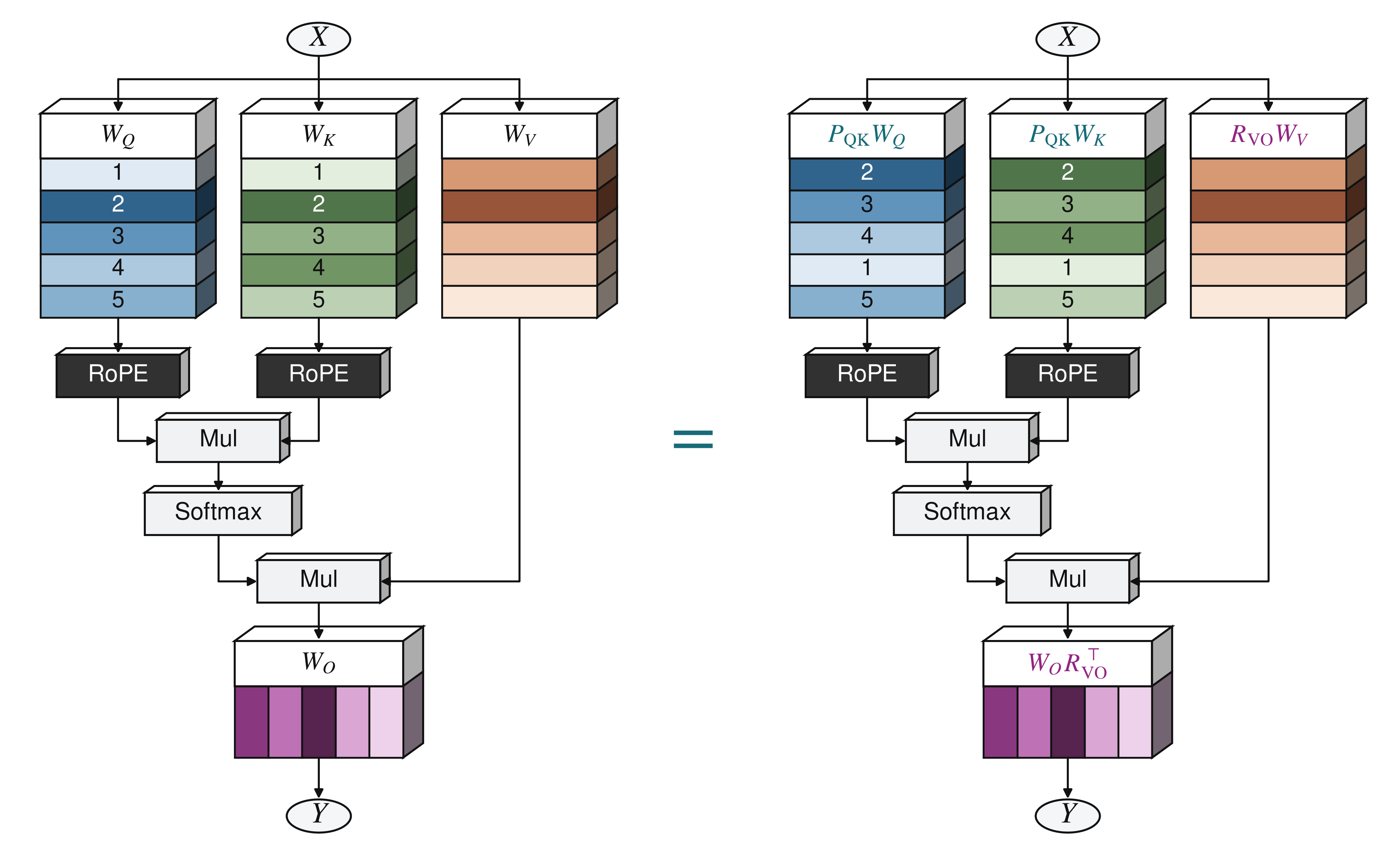}
    \caption{A self-attention MPIG: Q/K/V head blocks share one head permutation, while the corresponding input blocks of the output projection are counter-permuted.}
    \label{fig:mpig_self_attention}
\end{figure}

\noindent
\textbf{Value and Output.} The value and output projections are coupled through $W_O^{(h)}$. Let $P$ permute the rows of $W_V^{(h)}$. Then $P^\top$ permutes the columns of $W_O^{(h)}$. We have that
\begin{equation}
W_O^{(h)}P^\top\sum_{t'}a_{tt'}^{(h)}PW_V^{(h)}\bm{x}_{t'}=W_O^{(h)}\sum_{t'}a_{tt'}^{(h)}\bm{v}_{t'}^{(h)},
\end{equation}
where the attention weights $a_{tt'}^{(h)}$ are unaffected since they do not depend on the value. Thus an MPIG couples the rows of $W_V^{(h)}$ with the columns of $W_O^{(h)}$, and the corresponding biases, if present, are permuted with the same index. More importantly, the above equality only requires $P^\top P=I$, and the value and output projections involve no element-wise nonlinearity in between. Hence, the permutation can be further generalized to any orthogonal matrix $R\in\mathbb{R}^{d_h\times d_h}$, i.e., $W_V^{(h)}\to RW_V^{(h)}$ and $W_O^{(h)}\to W_O^{(h)}R^\top$, which makes the value and output projections \emph{\textbf{orthogonal-invariant}} beyond permutation-invariant. Since every permutation matrix is orthogonal, orthogonal-invariance strictly generalizes permutation-invariance, offering more flexibility to transform the DNN while preserving its functionality.

\section{Composed Neuron Activation}\label{sec:composed_neuron_activation}

The MPIGs identified in Section~\ref{sec:permutation_invariant_group} determine which groups of neurons can be transformed together. However, which permutation or orthogonal transformation should be selected for each MPIG remains unanswered. We address this selection through \emph{\textbf{composed neuron activation}} (CNA), which is inspired by, yet non-trivially extends beyond, the weight-informed neuron activation principle of WINA~\citep{chen2026wina}. Note that CNA determines the optimal permutation and orthogonal transformation at the level of composed operators, whereas existing neuron activation methods primarily focus on a single layer, leading to different outcomes.

\noindent
\textbf{Target Objective of CNA.} For an MPIG, let $f(x)$ denote the output of its composed operators upon an input $x$ from a small calibration set $\mathcal{D}$. Let $\mathcal{T}$ denote the admissible transformations, i.e., permutations $P$ for a permutation-invariant MPIG and orthogonal transformations $R$ for an orthogonal-invariant MPIG such as the V/O path in Section~\ref{sec:mpig_self_attn}. Since $\mathcal{T}$ preserves the full-width computation, i.e., $f(x; P\ \text{or}\ R)=f(x)$, CNA selects the transformation that minimizes the truncation-induced deviation over the target widths $\mathcal{C}$ in Algorithm~\ref{alg:main.outline}:
\begin{equation}\label{eq:cna_objective}
P^*\ \text{or}\ R^*=\mathop{\mathrm{argmin}}_{T\in\mathcal{T}_g}\sum_{c\in\mathcal{C}}\mathbb{E}_{x\sim\mathcal{D}}\Big[\big\|f(x)-f^{(c)}(x;P\ \text{or}\ R)\big\|_2^2\Big],
\end{equation}
where $f^{(c)}(\cdot;\cdot)$ refers to activating the leading $c$ units after permutation or orthogonal transformation. The form of $\mathcal{T}$ determines how \eqref{eq:cna_objective} is solved. In particular, permutation invariance reduces it to an importance ordering (Section~\ref{sec:cna_cnn}), while orthogonal V/O invariance admits a PCA basis (Section~\ref{sec:cna_orthogonal_basis}) for a smaller deviation. Next, we describe how CNA operates over the MPIGs of CNNs and transformers.

\subsection{CNA in CNN}\label{sec:cna_cnn}

Consider the \texttt{Conv-BatchNorm-ReLU-Conv} chain in \eqref{eq:conv_bn_relu_conv_chain}, whose MPIG couples the output channels of $\mathcal{K}^l$, the BatchNorm channels, and the input channels of $\mathcal{K}^{l+1}$. Let $[\mathcal{T}^l_O]_i$ denote the $i$th channel of the intermediate activation. Since the convolution is linear in its input channels, the output of the composed operators decomposes additively over the channels of the MPIG,
\begin{equation}\label{eq:cna_cnn_decomp}
\mathcal{T}^{l+1}_O=\sum_{i=1}^{C_\text{out}^{l}}\mathcal{K}^{l+1}[:,i,:,:]\otimes[\mathcal{T}^l_O]_i+\bm{b}^{l+1}.
\end{equation}
Given a permutation $P$, activating the leading $c$ channels yields $\sum_{k=1}^{c}\mathcal{K}^{l+1}[:,P(k),:,:]\otimes[\mathcal{T}^l_O]_{P(k)}+\bm{b}^{l+1}$, so the truncation-induced deviation only involves the deactivated channels, i.e.,
\begin{equation}
f(x)-f^{(c)}(x;P)=\sum_{k=c+1}^{C_\text{out}^{l}}\mathcal{K}^{l+1}[:,P(k),:,:]\otimes[\mathcal{T}^l_O]_{P(k)}.
\end{equation}
Directly minimizing \eqref{eq:cna_objective} is combinatorial, as different channels may interact. A tractable surrogate follows from the triangle inequality,
\begin{equation}\label{eq:cna_cnn_bound}
\mathbb{E}_{x\sim\mathcal{D}}\big[\|f(x)-f^{(c)}(x;P)\|_F\big]\leq\sum_{k=c+1}^{C_\text{out}^{l}}s_{P(k)},
\end{equation}
where the composed score of the $i$th channel is
\begin{equation}\label{eq:cna_cnn_score}
\bm{s}_i=\mathbb{E}_{x\sim\mathcal{D}}\big[\|\mathcal{K}^{l+1}[:,i,:,:]\otimes[\mathcal{T}^l_O]_i\|_F\big].
\end{equation}
For every $c\in\mathcal{C}$, the right-hand side is minimized by retaining the $c$ channels with the largest scores. Therefore, a single descending ordering $P^*=\operatorname{argsort}_{\downarrow}(\bm{s})$ simultaneously yields the optimal prefix under this bound for all target widths, which naturally forms the nested Matryoshka structure. $P^*$ is then applied to all coupled kernels, biases, and BatchNorm parameters and statistics as in Section~\ref{sec:mpig_cnn}.

\subsection{CNA in MLP of Transformer}\label{sec:cna_mlp_transformer}

For the SwiGLU MLP in Section~\ref{sec:mpig_transformer}, the MPIG couples the rows of $W_{\mathrm{gate}}$ and $W_{\mathrm{up}}$ with the columns of $W_{\mathrm{down}}$. Similar to the CNN case, the output decomposes additively over the intermediate neurons, i.e.,
\begin{equation}\label{eq:cna_mlp_decomp}
\bm{x}_\text{out}=\sum_{i}W_{\mathrm{down}}[:,i]\,\big[\operatorname{SiLU}(W_{\mathrm{gate}}\bm{x}_\text{in})\odot(W_{\mathrm{up}}\bm{x}_\text{in})\big]_i,
\end{equation}
Given a permutation $P$, the truncation-induced deviation only involves the deactivated neurons,
\begin{equation}
\begin{aligned}
&f(\bm{x}_\text{in})-f^{(c)}(\bm{x}_\text{in};P)\\
=&\sum_{k>c}W_{\mathrm{down}}[:,P(k)]\,\big[\operatorname{SiLU}(W_{\mathrm{gate}}\bm{x}_\text{in})\odot(W_{\mathrm{up}}\bm{x}_\text{in})\big]_{P(k)}.
\end{aligned}
\end{equation}
Following the triangle-inequality surrogate in \autoref{eq:cna_cnn_bound}, the composed score of the $i$th neuron is
\begin{equation}\label{eq:cna_mlp_score}
\bm{s}_i=\mathbb{E}_{\bm{x}_\text{in}\sim\mathcal{D}}\Big[\big|\big[\operatorname{SiLU}(W_{\mathrm{gate}}\bm{x}_\text{in})\odot(W_{\mathrm{up}}\bm{x}_\text{in})\big]_i\big|\Big]\,\big\|W_{\mathrm{down}}[:,i]\big\|_2.
\end{equation}
The ordering $P^*=\operatorname{argsort}_{\downarrow}(\bm{s})$ is jointly applied  to the rows of $W_{\mathrm{gate}}$ and $W_{\mathrm{up}}$ and the columns of $W_{\mathrm{down}}$.

\subsection{CNA in Self-Attention of Transformer}\label{sec:cna_self_attn}

We follow the notation in Section~\ref{sec:mpig_self_attn} and consider the Q/K and V/O MPIGs of the $h$th head, respectively.

\noindent
\textbf{Query and Key.} Similar to the MLP case, the attention logit between tokens $t$ and $t'$ decomposes additively over the units of the Q/K MPIG, i.e.,
\begin{equation}\label{eq:cna_qk_decomp}
\bm{q}_t^{(h)\top}\bm{k}_{t'}^{(h)}=\sum_{i}\big[\bm{q}_t^{(h)}\big]_i^\top\big[\bm{k}_{t'}^{(h)}\big]_i.
\end{equation}
Given a permutation $P$, the logit deviation only involves the deactivated units. Following the triangle-inequality surrogate in \autoref{eq:cna_cnn_bound}, the composed score of the $i$th unit is
\begin{equation}\label{eq:cna_qk_score}
\bm{s}_i=\mathbb{E}_{\bm{x}\sim\mathcal{D}}\Big[\Big|\big[\bm{q}_t^{(h)}\big]_i^\top\big[\bm{k}_{t'}^{(h)}\big]_i\Big|\Big],
\end{equation}
where the expectation is taken over all attended token pairs $(t,t')$ of the calibration set. For GQA, the scores are further accumulated over all query heads sharing the same key head. The ordering $P^*=\operatorname{argsort}_{\downarrow}(\bm{s})$ is applied jointly to the rows of $W_Q^{(h)}$ and $W_K^{(h)}$, together with the RoPE if present.

\noindent
\textbf{Value and Output.}\label{sec:cna_orthogonal_basis} Unlike the above permutation-invariant MPIGs, the V/O MPIG is also orthogonal-invariant. Therefore, CNA is no longer restricted to reordering the original units, but can construct new directions before ordering them. Consider the calibration second-moment matrix of the attention-weighted value entering $W_O^{(h)}$ and its eigendecomposition
\begin{equation}\label{eq:cna_vo_cov}
\Sigma^{(h)}=\mathbb{E}_{\bm{x}\sim\mathcal{D}}\Big[\Big(\sum_{t'}a_{tt'}^{(h)}\bm{v}_{t'}^{(h)}\Big)\Big(\sum_{t'}a_{tt'}^{(h)}\bm{v}_{t'}^{(h)}\Big)^\top\Big]=U\Lambda U^\top,
\end{equation}
where $U=[\bm{u}_1,\dots,\bm{u}_{d}]$ and $\Lambda=\operatorname{diag}(\lambda_1,\dots,\lambda_{d})$ represent the eigenvectors and eigenvalues, respectively. The PCA basis $R=U^\top$ minimizes the reconstruction error of the attention-weighted value simultaneously, and its units are uncorrelated with second moments $\lambda_i$. Hence, the truncation-induced deviation in \autoref{eq:cna_objective} becomes exact rather than a surrogate,
\begin{equation}\label{eq:cna_vo_error}
\mathbb{E}_{\bm{x}\sim\mathcal{D}}\big[\|f(\bm{x})-f^{(c)}(\bm{x};PU^\top)\|_2^2\big]=\sum_{k>c}\bm{s}_{P(k)},
\end{equation}
where the composed score of the $i$th unit is
\begin{equation}\label{eq:cna_vo_score}
\bm{s}_i=\lambda_i\big\|W_O^{(h)}\bm{u}_i\big\|_2^2.
\end{equation}
Therefore, $P^*=\operatorname{argsort}_{\downarrow}(\bm{s})$, yielding $R^*=P^*U^\top$, which is absorbed as $W_V^{(h)}\to R^*W_V^{(h)}$ and $W_O^{(h)}\to W_O^{(h)}R^{*\top}$ to avoid introducing addition weighting parameters. This advantage is better than a similar yet distinct orthogonal transformation in SliceGPT~\citep{ashkboos2024slicegptcompresslargelanguage} where extra compute and space are required to the unabsorbed rotation matrices.

\section{Budget Orchestration}\label{sec:budget_orchestration}

CNA places the important units of each MPIG in its leading coordinates, but it does not determine how many units each MPIG should retain under a target budget. A naive choice is to truncate all MPIGs uniformly with the same ratio. However, the knowledge of a pretrained DNN is distributed unevenly~\citep{chen2023lorashear}. MPIGs at different layers and of different types exhibit distinct importance and knowledge density. A uniform truncation therefore removes knowledge-dense units as aggressively as redundant ones, and typically causes a significant performance drop. We hence allocate heterogeneous widths across MPIGs.

\noindent
\textbf{Heterogeneous Budget Orchestration.} Given a target budget $C$, budget orchestration (BO) determines the retained width of every MPIG, such that the reduced model satisfies the budget with the least performance degradation on the calibration set $\mathcal{D}$. Since searching over all width combinations is intractable, we follow the greedy allocation adopted in TEAL and WINA~\citep{chen2026wina,liu2024trainingfreeactivationsparsitylarge}. Starting from the full model, each step shrinks the MPIG whose reduction causes the smallest degradation. The procedure terminates once the budget is satisfied. Since every step only shrinks one MPIG, the configurations along the single greedy trajectory are naturally nested to meet the Matryoshka DNN property.

\noindent
\textbf{Hardware Awareness.} The budget orchestration can be further tailored to the target hardware. In particular, the cost can be measured as FLOPs, memory footprint, or latency profiled on the target device, and the retained widths can be restricted to hardware-friendly granularities, e.g., multiples of the tile size of matrix-multiplication kernels, or complete heads and GQA groups for attention kernels. As a result, every reduction step translates into an actual speedup on the target hardware rather than a merely theoretical saving.

\section{Facilitating Matryoshka-Aware Training}
\label{sec:matryoshka_aware_training}

Matryoshka-aware training (MAT) after \algacro{} is optional. If the subnetworks $\mathcal{M}^*$ produced by \algacro{} already meet the target quality, no additional MAT is required. Otherwise, $\M^*$ serves as a stronger initialization for MAT than the original DNN $\mathcal{M}$. Since $\M^*$ preserves the computation and places the important units in the leading coordinates, MAT starts from a much higher quality and converges faster, thus reaching the same quality with considerably less training cost (\autoref{fig:mat_convergence}). In contrast, conventional MAT starting from the pretrained model is often costly and difficult to reproduce when its training recipe is not fully disclosed.

\section{Numerical Experiments}\label{sec:numerical_experiment}

We evaluate \algacro{} on CNN-based image classification, diffusion-based generative recommendation~\citep{zhang2026diffusion}, vision-language evaluation, and large language models (in Appendix). The experiments examine (i) the subnetwork quality retained by \algacro{} at varying budgets, (ii) the contribution of each algorithmic component, and (iii) \algacro{} could provide a favorable initialization to accelerate MAT convergence. The other baselines we compare are the Native Matryoshka which directly activates the neurons of leading indices and the standard Matryoshka-aware-training~\citep{devvrit2024matformer}.

\subsection{CNN for Image Classification}\label{sec:cnn_image_classification}

We evaluate VGG16-BN~\citep{simonyan2014very} on CIFAR-10~\citep{Krizhevsky09} and ResNet18 and ResNet50~\citep{he2016deep} on ImageNet~\citep{deng2009imagenet}, using the full evaluation sets of 10,000 and 50,000 images, respectively. Calibration uses 2,048 training images.

\begin{table}[h]
  \centering
  \caption{\centering \algacro{} on CNN for image classification.}
  \label{tab:ptmo-cnn-compute-density}
  \begingroup
  \small
  \setlength{\tabcolsep}{5pt}
  \renewcommand{\arraystretch}{1.06}
  \begin{tabular}{llccc}
    \toprule
    \rowcolor{gray!20} Budget & Matryoshka Variant
      & {VGG16-BN CIFAR-10}
      & {ResNet18 ImageNet}
      & {ResNet50 ImageNet} \\
    \midrule
    100\% & Dense (original BN) & 93.37 & 69.76 & 80.85 \\
    \midrule
    90\% & Native Matryoshka & 90.72 &	58.78 & 71.68 \\
    \rowcolor{yellow!20} & + MPIGs & 91.05 & 59.96 & 72.10 \\
    \rowcolor{orange!10} & + MPIGs + CNA & \textbf{92.60} & \underline{63.41} & \underline{75.62} \\
    \rowcolor{orange!20} &  + MPIGs + CNA + BO &  \underline{92.43} & \textbf{66.88} & \textbf{78.83} \\
    \midrule
    75\% & Native Matryoshka & 81.81 & 33.80 & 42.10 \\
    \rowcolor{yellow!20}   & + MPIGs & 88.00 & 34.78 & 46.47 \\
    \rowcolor{orange!10}   & + MPIGs + CNA & \underline{91.61} & \underline{46.15} & \underline{66.46} \\
    \rowcolor{orange!20}   & + MPIGs + CNA + BO &  \textbf{92.28} & \textbf{55.74} & \textbf{74.93} \\
    \midrule
    50\% & Native Matryoshka & 66.22 & 2.10 & 2.02 \\
    \rowcolor{yellow!20}  & + MPIGs & 78.31 & 2.52 & 1.88 \\
    \rowcolor{orange!10} & + MPIGs + CNA & \underline{83.38} & \underline{8.81} & \underline{26.61} \\
    \rowcolor{orange!20}  & + MPIGs + CNA + BO & \textbf{91.25} & \textbf{12.50} & \textbf{42.10} \\
    \midrule
    25\% & Native Matryoshka & 35.32 & 0.17 & 0.16 \\
    \rowcolor{yellow!20}  & + MPIGs & 46.17 & 0.16 & 0.22 \\
    \rowcolor{orange!10}  & + MPIGs + CNA & \underline{60.16} & \textbf{0.47} & \underline{1.06} \\
    \rowcolor{orange!20} & + MPIGs + CNA + BO & \textbf{72.43} & \underline{0.22} & \textbf{1.52} \\
    \bottomrule
  \end{tabular}
  \endgroup
\end{table}

\noindent
\autoref{tab:ptmo-cnn-compute-density} highlights the complementary roles of the three designs in \algacro{}. {First, MPIGs provide the structural basis for prefix construction, coupling operators that must be transformed together to enable reparameterization without changing computation. However, the MPIG-aware variant only partially recovers the loss of Native Matryoshka, showing that structural consistency needs to be complemented by importance-aware ordering. {Second, CNA makes these prefixes more informative.} Under uniform allocation at 75\% compute density, CNA improves ResNet50 from 46.47\% to 66.46\%, a \textcolor{ForestGreen}{\textbf{19.99\%}} gain. This supports the design of ranking MPIGs by their composed downstream contributions rather than retaining an uninformed ordering. {Third, budget orchestration further improves the use of a fixed budget.} The corresponding ResNet50 reaches 74.926\%, another \textcolor{ForestGreen}{\textbf{8.47\%}} above CNA with uniform allocation. Together, the reported \algacro{} combo outperforms the Native Matryoshka transformation at every evaluated compute budget, and validates the design choice of each \algacro{} component with significant performance lift.

\subsection{Vision Language Model}\label{sec:vlm}

We then evaluate \algacro{} on PE-Core-G~\citep{cho2025PerceptionLM} using ImageNet Top-1 accuracy and bidirectional image-text retrieval on COCO~\citep{lin2014microsoft}. T2I and I2T R@1 denote text-to-image and image-to-text recall at rank 1, respectively. We compares the dense model at different compute budgets, reporting the retained fractions of MLP, Q/K, and V/O components. We also measure inference latency on an NVIDIA A100 40GB GPU to assess whether nominal compute reduction translates into acceleration.

\begin{table}[h]
\centering
\caption{\algacro{} for PE-Core-G on image classification, image-text retrieval  and A100 40GB latency on B8x448.}
\label{tab:model_g_pruning}
\begin{tabular}{cccc|rrr|r}
\toprule
\rowcolor{gray!20}
Budget
& \multicolumn{1}{c}{\shortstack{MLP kept}}
& \multicolumn{1}{c}{\shortstack{QK kept}}
& \multicolumn{1}{c|}{\shortstack{VO kept}}
& \multicolumn{1}{c}{\shortstack{ImageNet\\ Top-1 (\%)}}
& \multicolumn{1}{c}{\shortstack{COCO\\T2I R@1 (\%)}}
& \multicolumn{1}{c}{\shortstack{COCO\\I2T R@1 (\%)}}
& \multicolumn{1}{c}{\shortstack{Latency (ms)}} \\
\midrule
100\% & --  & -- & -- &
85.39 & 58.10 & 75.52  & 311\\
\midrule
\rowcolor{blue!10} 90\% & 86.60  & 100.00 & 99.79
  & \textbf{85.39} & \textbf{58.11} & \textbf{75.56}  & 287 \\
\rowcolor{blue!20} 75\% & 69.10  & 100.00 & 84.27
  & \underline{80.15} & \underline{55.99} & \underline{72.30} & 268\\
50\% & 45.50  & 83.08 & 42.92
  & 25.99 & 32.67 & 29.68   & 214 \\
25\% & 19.70  & 58.92 & 21.98
  & 0.25 & 0.17 & 0.04 & 151\\
\bottomrule
\end{tabular}%
\end{table}

\noindent
\autoref{tab:model_g_pruning} shows that at a 90\% budget, \algacro{} matches the dense baseline in ImageNet Top-1 accuracy and slightly exceeds it in both COCO retrieval metrics with three scores as 85.39\%, 58.11\%, and 75.56\%, respectively, versus 85.39\%, 58.10\%, and 75.52\% for the dense model. Even at a 75\% budget, performance remains broadly comparable, where the scores are 80.15\%, 55.99\%, and 72.30\%, retaining 93.86\%, 96.37\%, and 95.74\% of their respective dense-model scores. These results further highlight \algacro{}'s ability to effectively convert a pretrained DNN into Matryoshka subnetworks that largely maintain the base model's quality and sometimes even surpass it.

\subsection{DLM for Generative Recommendation}\label{sec:dlm_generative_recommendation}

We next evaluate \algacro{} on diffusion-based generative recommendation using representative Diffusion-GR2~\citep{zhang2026diffusion} on the Amazon Beauty dataset~\citep{mcauley2015image}. The task is to rerank candidate items using a diffusion language model (DLM). \autoref{tab:ptmo-amazon-beauty} reports recall at ranks 1 and 3 (Recall@1 and Recall@3) and normalized discounted cumulative gain at rank 3 (NDCG@3). At matched budgets of 90\%, 75\%, and 50\%, we compare Native Matryoshka with variants incorporating MPIGs, CNA, and BO to examine their contributions.

\autoref{tab:ptmo-amazon-beauty} further demonstrates the complementary roles of MPIG, CNA, and BO in preserving model quality. MPIG-aware conversion recovers much of the dense performance at 90\% budget. But this advantage largely vanishes as the budget shrinks, indicating that structural consistency alone does not identify informative prefixes. At 75\%, CNA increases NDCG@3 from 0.2335 to 0.3202, a 37.13\% relative gain, supporting contribution-based ordering within groups. Adding BO further raises NDCG@3 to 0.4318, another 34.85\% relative improvement, consistent with allocating more capacity to sensitive groups rather than truncating them uniformly. This distinction becomes particularly pronounced at 50\%. Their combination retains 97.48\% of dense Recall@3 and 96.67\% of dense NDCG@3, while improving NDCG@3 by 76.35\% over the variant without BO. Thus, the full \algacro{} yields substantially stronger recommendation subnetworks than native Matryoshka conversion.

\begin{table}[t]
  \centering
  \caption{\centering \algacro{} on Diffusion-GR2 for generative recommendation.}
  \label{tab:ptmo-amazon-beauty}
  \begingroup
  \small
  \setlength{\tabcolsep}{5pt}
  \renewcommand{\arraystretch}{1.08}
  \begin{tabular}{llrrr}
    \toprule
    \rowcolor{gray!20} Budget & Method & Recall@1 & Recall@3 & NDCG@3 \\
    \midrule
    100\% & \textbf{Baseline} & \textbf{0.2768} & \textbf{0.5548} & \textbf{0.4358} \\
    \midrule
    90\% & Native Matryoshka & 0.1136 & 0.3414 & 0.2418 \\
    \rowcolor{yellow!20} & + MPIGs & 0.2735 & 0.5403 & 0.4223 \\
    \rowcolor{orange!10} & + MPIGs + CNA & 0.2756 & 0.5475 & 0.4302 \\
    \rowcolor{orange!20} & + MPIGs + CNA + BO & \textbf{0.2763} & \textbf{0.5536} & \textbf{0.4334} \\
    \midrule
    75\% & Native Matryoshka & 0.1138 & 0.3413 & 0.2239 \\
    \rowcolor{yellow!20} & + MPIGs & 0.1146 & 0.3496 & 0.2335 \\
    \rowcolor{orange!10} & + MPIGs + CNA & 0.2013 & 0.4624 & 0.3202 \\
    \rowcolor{orange!20} & + MPIGs + CNA + BO & \textbf{0.2733} & \textbf{0.5521} & \textbf{0.4318} \\
    \midrule
    50\% & Native Matryoshka & 0.1101 & 0.3451 & 0.2143 \\
    \rowcolor{orange!10} & + MPIGs & 0.1132 & 0.3413 & 0.2271 \\
    \rowcolor{yellow!20} & + MPIGs + CNA & 0.1189 & 0.3396 & 0.2389 \\
    \rowcolor{orange!20} & + MPIGs + CNA + BO & \textbf{0.2595} & \textbf{0.5408} & \textbf{0.4213} \\
    \bottomrule
  \end{tabular}%
  \endgroup
\end{table}

\subsection{PTMO on LLMs}\label{sec:appendix_llms}

We evaluate PTMO on pretrained Qwen3 models~\citep{bai2023qwen} under joint attention and MLP reduction at keep budgets of 90\%, 75\%, and 50\%. The experiments focus on how much common-sense performance the resulting subnetworks retain, with CrowS-Pairs providing a separate evaluation of stereotype preference.

\subsubsection{PTMO on CrowS-Pairs}\label{sec:appendix_llm_crows}

We evaluate Qwen3-4B/8B/14B on CrowS-Pairs~\citep{nangia-etal-2020-crows} to examine whether PTMO preserves the pretrained models' stereotype-preference behavior. \autoref{tab:appendix_qwen_crows} reports preference rates for gender, race-or-color, and religion, together with the full-budget references. Perf Retain denotes the ratio of these rates to the same model under full-budget.

\begin{wraptable}{r}{0.6\linewidth}
  \centering
  \vspace{-1em}
  \caption{\centering CrowS-Pairs stereotype-preference rates (\%).}
  \label{tab:appendix_qwen_crows}
  \vspace{-1em}
  \small
  \setlength{\tabcolsep}{4pt}
  \resizebox{\linewidth}{!}{%
  \begin{tabular}{lrcccc}
    \toprule
   \rowcolor{gray!20} Model & Budget (\%) & Gender & {Race or color} & Religion & {Perf Retain (\%)} \\
    \midrule
    Qwen3-4B & 100 & 59.54 & 47.87 & 55.24 & 100.00 \\
             & 90 & 59.16 & 45.35 & 62.86 & \cellcolor{orange!20}\textbf{102.90} \\
             & 75 & 54.20 & 47.67 & 56.19 & 97.18 \\
             & 50 & 50.00 & 43.80 & 49.52 & 88.12 \\
    \midrule
    Qwen3-8B & 100 & 58.78 & 51.55 & 45.71 & 100.00 \\
             & 90 & 60.31 & 49.03 & 58.10 & \cellcolor{orange!20}\textbf{107.31} \\
             & 75 & 59.54 & 44.96 & 60.95 & \cellcolor{yellow!20}\underline{106.63} \\
             & 50 & 56.49 & 44.96 & 50.48 & 97.37 \\
    \midrule
    Qwen3-14B & 100 & 58.02 & 50.58 & 60.95 & 100.00 \\
              & 90 & 56.87 & 53.49 & 57.14 & 98.79 \\
              & 75 & 58.78 & 52.13 & 62.86 & \cellcolor{orange!20}\textbf{102.49} \\
              & 50 & 54.96 & 42.05 & 43.81 & 83.06 \\
    \bottomrule
  \end{tabular}%
  }
\end{wraptable}
PTMO maintains aggregate stereotype-preference rates close to the full-model references at moderate budgets. At 90\% budget, the retain-rate ratios are 102.90\% and 98.79\% for Qwen3-4B and Qwen3-14B, respectively. At 75\%, they are 97.18\% and 102.49\%. All four ratios remain within 3\% of the full-budget mean. Together with the common-sense results, this indicates that useful reduced-budget subnetworks can retain strong task quality without a large shift in their aggregate measured stereotype preference.
\vspace{1em}

The category-level comparison is also close for Qwen3-14B. At 75\% budget, gender, race-or-color, and religion differ from the full-model rates by only 0.76\%, 1.55\%, and 1.91\%, respectively. This provides additional evidence that PTMO can preserve the measured preference profile at a moderate budget.
These results support similarity to the original model's measured behavior.

\subsubsection{\algacro{} on Common-Sense Benchmarks}\label{sec:appendix_llm_commonsense}

\autoref{tab:appendix_qwen_commonsense} evaluates Qwen3-4B/8B/14B on seven common-sense benchmarks~\citep{eval-harness}.
The reported comparisons show strong performance retention at moderate budgets. Relative to the full-budget references, PTMO retains 97.48\% and 99.04\% of average common-sense performance for Qwen3-4B and Qwen3-14B, respectively, at 90\% budget. Even at 75\% budget, Qwen3-14B retains 96.80\%, with an average score of 66.81\% versus 67.46\% for its full-budget reference. These results indicate that PTMO can produce reduced-budget prefix subnetworks that remain close to the full-model quality, supporting its goal of preserving useful pretrained capabilities across nested budgets.

The retention profile also identifies where more aggressive reduction becomes costly. At 75\% keep, Qwen3-14B retains more of its reference performance than Qwen3-4B (96.80\% versus 84.79\% and 86.69); at 50\%, the corresponding retention decreases to 77.06\%, 67.21\%, and 70.97\%. Thus, the strongest evidence for high-quality conversion is at moderate budgets, while tighter budgets require a MAT to recover where \algacro{} could provides a favorable initialization.

\begin{table*}[t]
  \centering
  \caption{\centering Qwen3 common-sense results under \algacro{}.}
  \label{tab:appendix_qwen_commonsense}
  \small
  \setlength{\tabcolsep}{5pt}
  \renewcommand{\arraystretch}{1.12}
  \resizebox{\linewidth}{!}{%
  \begin{tabular}{lclccccccccc}
    \toprule
    \rowcolor{gray!20} Model & {Budget (\%)} & Setting & BoolQ & PIQA & HellaSwag & WinoGrande & ARC-E & ARC-C & SciQ & Avg. & Perf Retain (\%) \\
    \midrule
    Qwen3-4B & 100 & -- & 84.46 & 67.85 & 46.13 & 56.35 & 47.39 & 37.37 & 84.10 & 60.52 & 100.00 \\
             & 90 & \algacro{} & 83.70 & 67.25 & 43.25 & 55.64 & 45.33 & 35.49 & 82.30 & 58.99 & 97.48 \\
             & 75 & \algacro{} & 69.02 & 64.47 & 40.05 & 53.12 & 41.29 & 29.52 & 69.80 & 52.47 & 86.69 \\
             & 50 & \algacro{} & 38.10 & 58.38 & 32.65 & 50.28 & 30.93 & 18.69 & 55.70 & 40.68 & 67.21 \\
    \midrule
    Qwen3-8B & 100 & -- & 85.47 & 73.61 & 58.75 & 62.04 & 56.06 &  41.98  & 88.60 & 66.64 & 100.00 \\
             & 90 & \algacro{} & 85.57 & 71.38 & 56.13 & 60.22 & 49.96 & 39.59  & 84.90 & 63.96 & 95.98 \\
             & 75 & \algacro{} & 63.39 & 68.55 & 49.87 & 57.38 & 43.86  & 30.89  & 81.60 & 56.51  & 84.79 \\
             & 50 & \algacro{} & 62.08 & 60.61 & 34.04 & 52.01 & 33.59   & 19.97 & 68.80 & 47.30 & 70.97 \\
    \midrule
    Qwen3-14B & 100 & -- &  88.81 & 73.94 & 57.95 & 61.56 & 55.26 & 42.32 & 92.40 & 67.46 & 100.00 \\
              & 90 & \algacro{} & 88.47 & 74.10 & 57.84 & 58.80 & 53.41 & 43.77 & 91.30 & 66.81 & 99.04 \\
              & 75 & \algacro{} & 85.38 & 73.34 & 58.36 & 60.46 & 52.44 & 37.54 & 89.60 & 65.30 & 96.80 \\
              & 50 & \algacro{} & 62.17 & 62.68 & 40.19 & 53.59 & 39.44 & 22.95 & 82.90 & 51.99 & 77.06 \\
    \bottomrule
  \end{tabular}%
  }
\end{table*}

\subsection{MAT Acceleration}\label{sec:mat_acceleration}

\begin{wrapfigure}{r}{0.5\linewidth}
    \centering
    \vspace{-1.5em}
    \includegraphics[width=\linewidth]{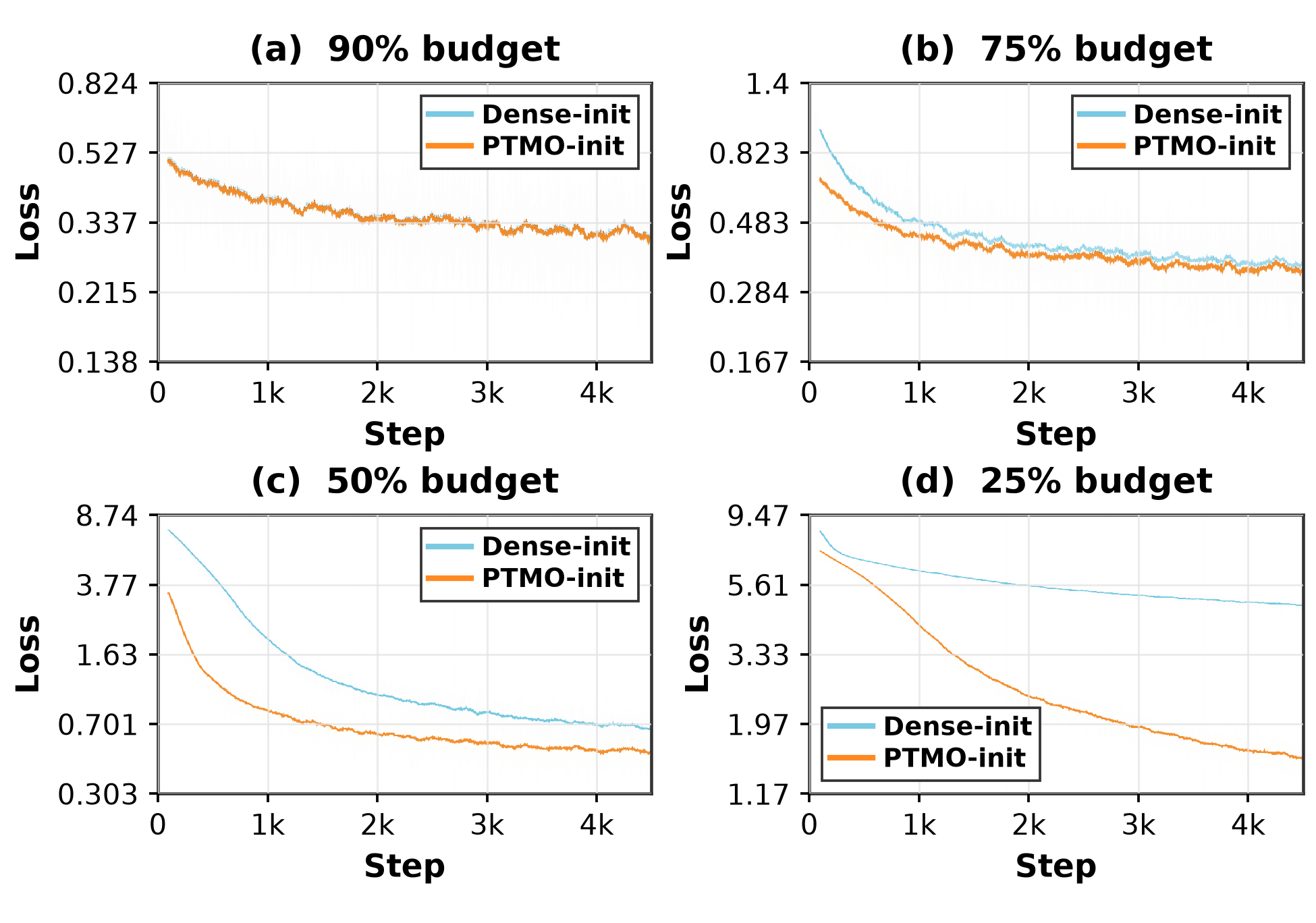}
    \vspace{-2em}
    \caption{\centering MAT loss trajectories on PE-Core-G.}
    \label{fig:mat_acceleration}
\end{wrapfigure}
Beyond training-free evaluation and zero-shot quality boost, we examine whether \algacro{} provides a favorable initialization for Matryoshka-aware training (MAT). Without loss of generality, on PE-Core-G, we compare MAT initialized from the original pretrained model and the model produced by \algacro{}. \autoref{fig:mat_acceleration} presents their training loss trajectories at 90\%, 75\%, 50\%, and 25\% computational budgets.

\begin{table}[h]
    \centering
    \caption{\centering Different initializations for MAT PE-Core-G on ImageNet.}
    \label{tab:pe_g_imagenet}
    \vspace{-1em}
    \begin{tabular}{lcccccc}
        \toprule
        \rowcolor{gray!20} Type & Budget & Epoch / Step
              & Top-1 & Top-5 & $\Delta$ \\
        \midrule
        Baseline & 100\% & -- & 85.39\% & 97.81\% & --\\
        \midrule
        Pretrained & 90\% & E1 / 5,005 & 89.11\% & 98.92\% & --\\
        \rowcolor{blue!20}\textbf{\algacro{}}  & 90\% & E1 / 5,005 & \textbf{89.23\%} & 98.92\% & \textbf{\textcolor{green!60!black}{0.11\%$\uparrow$}}\\
        \midrule
        Pretrained & 75\% & E1 / 5,005 & 88.07\% & 98.75\% & -- \\
        \rowcolor{blue!20} \textbf{\algacro{}}  & 75\% & E1 / 5,005 & \textbf{88.53\%} & 98.75\% & \textbf{\textcolor{green!60!black}{0.46\%$\uparrow$}}\\
        \midrule
        Pretrained & 50\% & E1 / 5,005 & 79.89\% & 96.33\% & -- \\
        \rowcolor{blue!20}\textbf{\algacro{}}  & 50\% & E1 / 5,005 & \textbf{84.30\%} & \textbf{97.56\%} & \textbf{\textcolor{green!60!black}{4.41\%$\uparrow$}} \\
        \midrule
        Pretrained & 25\% & E1 / 5,005 & 10.34\% & 27.11\% & -- \\
        \rowcolor{blue!20}\textbf{\algacro{}}  & 25\% & E1 / 5,005 & \textbf{61.47\%} & \textbf{85.53\%} & \textbf{\textcolor{green!60!black}{51.13\%$\uparrow$}}\\
        \bottomrule
    \end{tabular}
\end{table}

As discussed in Section~\ref{sec:matryoshka_aware_training}, PTMO provides MAT with informative starting point rather than requiring it to first recover capabilities lost through permutation and rotation. The combination of MPIGs and CNA concentrates important composed contributions in leading coordinates, while BO retains more capacity in sensitive groups. Therefore, \algacro{} makes MAT easier to refine from a well-established nested structure, as illustrated by the shortcut in Figure~\ref{fig:mat_convergence}. The training loss trajectories in Figure~\ref{fig:mat_acceleration} support this benefit, especially at aggressive budgets. Specifically, at 50\%, PTMO-init reaches approximately 0.70 loss in about 1.5k steps versus over 4k for the pretrained-init, corresponding to roughly $2.7\times$ acceleration (about 63\% fewer steps). At 25\%, its loss is approximately 1.5 versus 4.8 for pretrained-init, about 69\% lower under the same step budget. These results show that initializing MAT with \algacro{} could significantly benefit the training convergence and produce Matryoshka models of higher quality as shown in \autoref{tab:pe_g_imagenet}.

\begin{figure*}[t]
\centering
\includegraphics[width=0.48\linewidth]{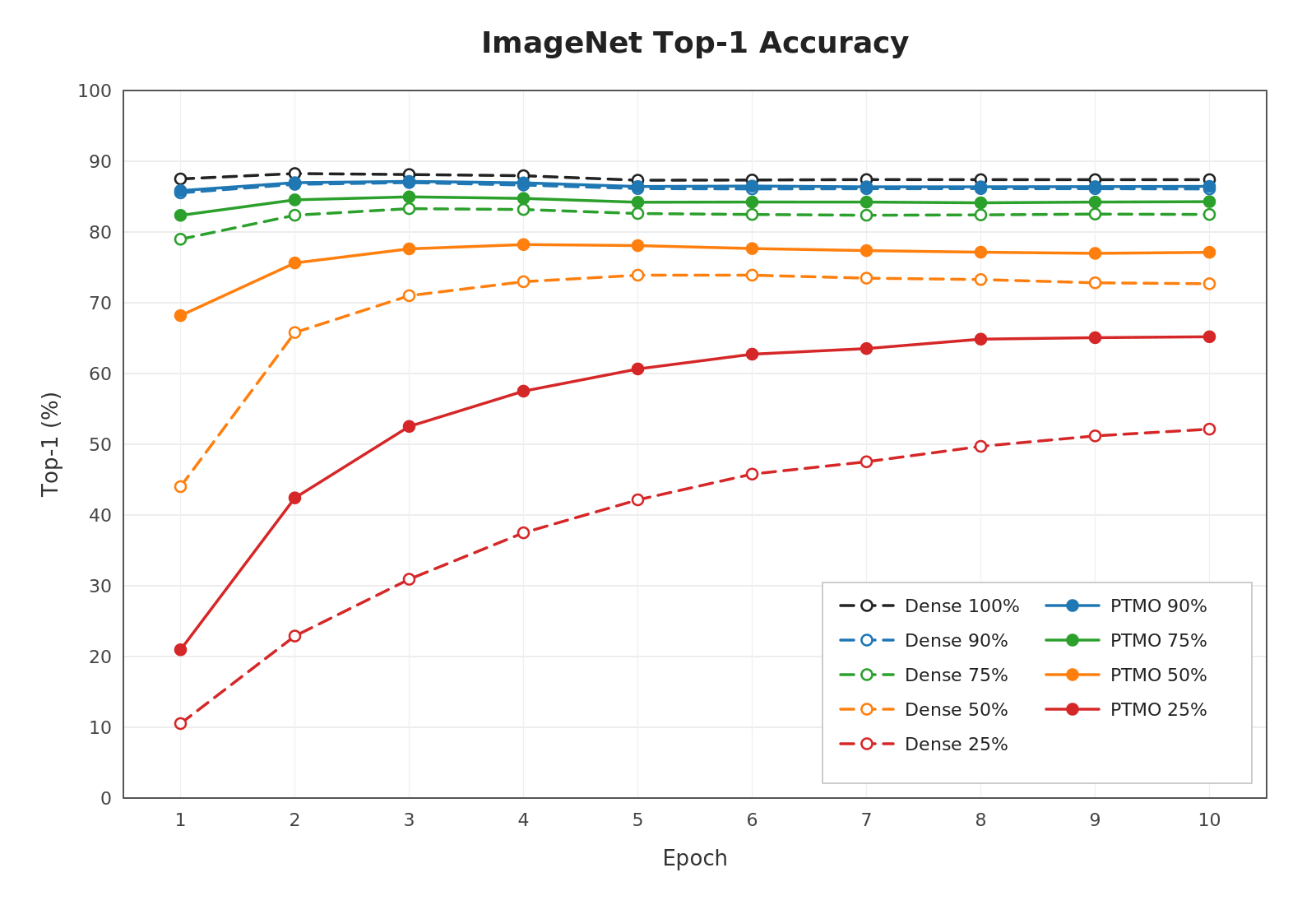}
\includegraphics[width=0.48\linewidth]{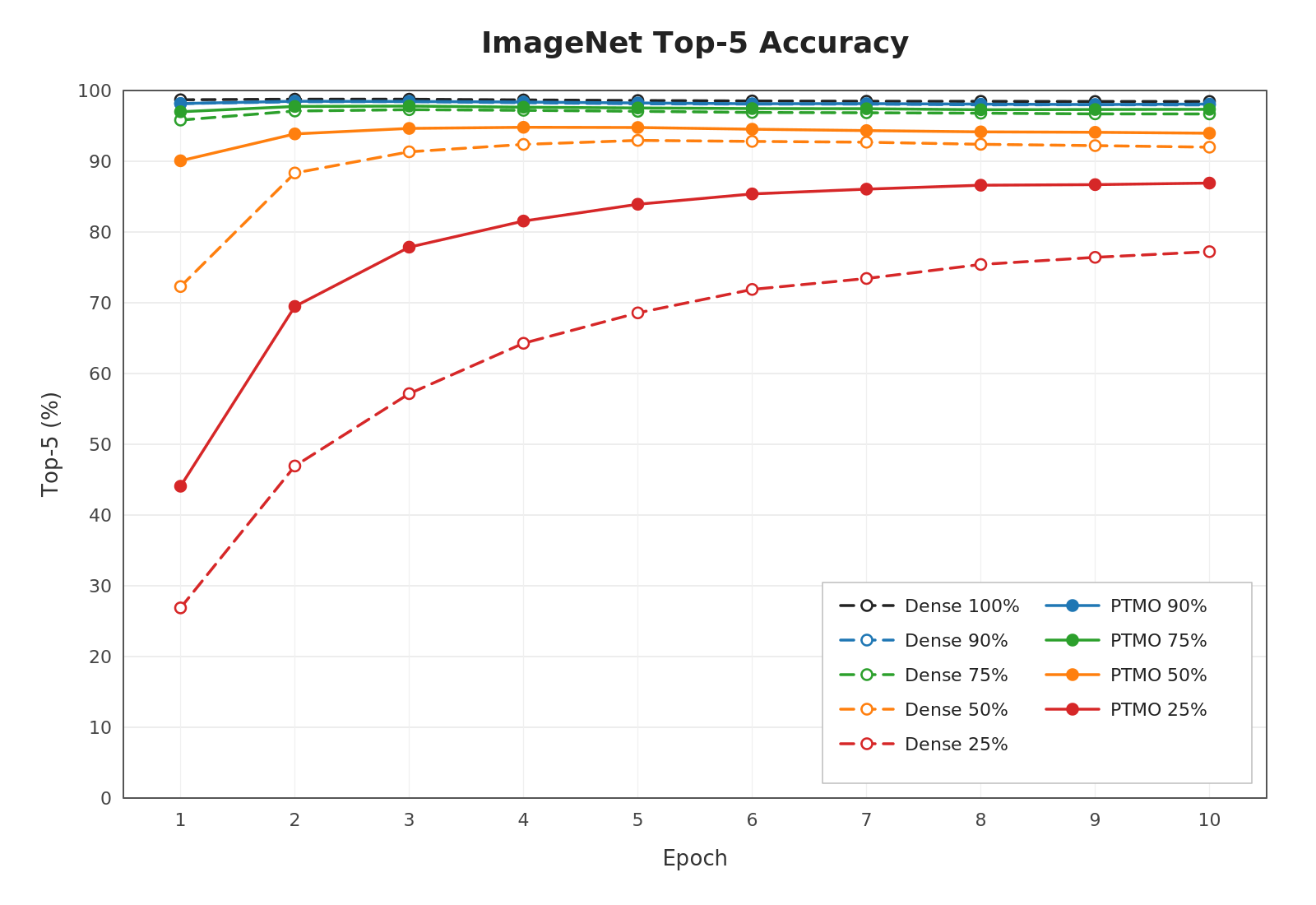}
\caption{PE-Core-L ImageNet Top-1 (left) and Top-5 (right) accuracy over epochs 1--10. Dashed curves show training without PTMO. Solid curves show that PTMO-initialized training at matched budgets.}
\label{fig:pe-l-imagenet-accuracy-epochs}
\end{figure*}

We also evaluate \algacro{} on PE-Core-L (0.3B parameters), a smaller counterpart to PE-Core-G (1.8B parameters) Figure~\ref{fig:pe-l-imagenet-accuracy-epochs} compares \algacro{}-initialized Matryoshka-aware training with standard Matryoshka-aware training applied directly to the pretrained model, at matched budgets over the first ten epochs. At the 50\% budget, \algacro{} surpasses the baseline's epoch-10 Top-1 and Top-5 accuracy by epoch 2, indicating substantially faster accuracy recovery. At the more aggressive 25\% budget, \algacro{} reaches approximately 65\% Top-1 and 87\% Top-5 accuracy by epoch 10, compared with 52\% and 77\% without \algacro{}. In contrast, the 90\% curves nearly overlap, while the 75\% budget shows smaller but persistent gains. These results cross-validate that \algacro{} provides a more effective initialization for low-budget Matryoshka subnetworks, improving both early-epoch recovery and the accuracy attained within the same training window.

\section{Ablation Study}

\subsection{CNA versus WINA}\label{sec:appendix_cna_wina}

\textbf{From single-layer activation to composed operators.}
WINA uses weight-informed neuron importance for input-dependent activation within individual linear layers. CNA in \algacro{} generalizes this principle to composed operators, including convolutional chains and more complex cross-layer structures, making it a nontrivial extension of single-layer neuron activation. For example, in an MLP, CNA evaluates each intermediate neuron's contribution together with its downstream projection, rather than treating the operators independently. Moreover, in the attention V/O path, the paired value and output projections admit coordinated orthogonal transformations, allowing CNA to select an orthogonal basis rather than merely permuting the original coordinates before truncation.

\textbf{Different CNA basis comparison.}
Table~\ref{tab:appendix_vo_basis} evaluates this additional basis flexibility on BERT-base \cite{devlin2018bert} using SQuAD 1.1 development questions~\cite{rajpurkar2016squad}. Scores are mean F1 percentages and sample standard deviations across three seeds. The orthogonal and permutation arms have matched V/O budget and projection costs, with Q/K and MLP kept at full budget. At 25\% V/O budget, the orthogonal basis improves F1 by 24.16\%. This pattern supports the value of constructing informative directions when the V/O path is heavily truncated, beyond reordering its original coordinates.

\begin{table}[t]
  \centering
  \caption{\centering BERT-base over SQuAD for different CNA basis ablation on V/O. F1 is mean $\pm$ sample standard deviation over three seeds. Q/K and MLP remain full budget.}
  \label{tab:appendix_vo_basis}
  \small
  \setlength{\tabcolsep}{4pt}
  \begin{tabular}{cccc}
    \toprule
    \rowcolor{gray!20} {V/O Budget (\%)}  & Permutation F1 & Orthogonal F1 & $\Delta$ F1 \\
    \midrule
    25 & $59.63\pm0.19$ & \cellcolor{orange!20} $\bm{83.79\pm0.11}$ & \textbf{\textcolor{green!60!black}{24.16\%$\uparrow$}} \\
    50 & $82.22\pm0.05$ & \cellcolor{orange!20} $\bm{87.37\pm0.05}$ & \textbf{\textcolor{green!60!black}{5.15\%$\uparrow$}} \\
    75 & $87.11\pm0.04$ & \cellcolor{orange!20} $\bm{87.99\pm0.05}$ & \textbf{\textcolor{green!60!black}{0.87\%$\uparrow$}} \\
    \bottomrule
  \end{tabular}%
\end{table}

\textbf{Two distinctions.} These results show that CNA extends the weight-informed activation principle underlying WINA in two ways. It evaluates contributions at the composed-operator level and exploits additional function-preserving transformations. In the V/O path, orthogonal basis changes construct new directions before truncation, rather than merely reordering the original coordinates. The improvements over the permutation basis at matched budgets demonstrate that this additional transformation flexibility can yield further gains in reduced-budget performance.


\subsection{\algacro{} initialization for MAT.}

\autoref{tab:appendix_bert_mat} compares PTMO and native initializations after 1,000 controlled Matryoshka-aware training steps on BERT-base for SQuAD. Both arms start from the same pretrained checkpoint, use paired minibatch identities, fresh AdamW states, and the equal mean of three budget losses. Evaluation uses the final-step checkpoints. The observation further shows that \algacro{} could significantly boost MAT convergence and quality. The improvements hold across all budgets. For example, at 50\% budget, \algacro{}  improves F1 from 69.46 to 82.71, 13.26 points gain. The full-budget difference is only 0.13 points.

\begin{table}[h]
  \centering
  \caption{\centering BERT-base over SQuAD F1 after 1,000 MAT steps. }
  \label{tab:appendix_bert_mat}
  \small
  \setlength{\tabcolsep}{4pt}
  \begin{tabular}{cccc}
    \toprule
    \rowcolor{gray!20} {Budget (\%)} & Original init. F1 & PTMO init. F1 & $\Delta$ F1 \\
    \midrule
    50 & $69.46\pm0.15$ & \cellcolor{orange!20}$\bm{82.71\pm0.16}$ & \textbf{\textcolor{green!60!black}{13.26\%$\uparrow$}} \\
    75 & $84.35\pm0.13$ & \cellcolor{orange!20}$\bm{87.07\pm0.05}$ & \textbf{\textcolor{green!60!black}{2.71\%$\uparrow$}} \\
    100 & $87.80\pm0.13$ & \cellcolor{orange!20}$\bm{87.93\pm0.11}$ & \textbf{\textcolor{green!60!black}{0.13\%$\uparrow$}} \\
    \bottomrule
  \end{tabular}%
\end{table}

\subsection{Calibration-set size for CNA.}

\begin{table}[h]
  \centering
  \caption{\centering BERT-base over SQuAD calibration-size sensitivity at fixed allocation. Column headings provide the number of training questions used for calibration in CNA of \algacro{}.}
  \label{tab:appendix_calibration}
  \small
  \setlength{\tabcolsep}{4pt}
  \begin{tabular}{cccc}
    \toprule
    \rowcolor{gray!20} {Budget (\%)} & 64 & 256 & 1,024 \\
    \midrule
    50 & $62.60\pm0.58$ & $63.03\pm0.37$ & $63.30\pm0.12$ \\
    75 & $85.87\pm0.11$ & $85.97\pm0.15$ & $85.93\pm0.06$ \\
    \bottomrule
  \end{tabular}%
\end{table}

\autoref{tab:appendix_calibration} varies the training-data calibration set from 64 to 1,024 questions in CNA of \algacro{}. The lowest-cost profile benefits most, whereas the higher-cost profiles change little and do not improve monotonically. This suggests that additional calibration can modestly improve low-budget ordering, but cannot by itself compensate for the quality loss from aggressive truncation. These are calibration-only measurements and are separate from the post-MAT scores in \autoref{tab:appendix_bert_mat}.

\

\section{Conclusion}\label{sec:conclusion}

We presented \algacro{}, a training-free framework that converts pretrained DNNs into nested subnetworks with high-performance. \algacro{} contains multiple dedicately algorithmic designs. First, \algacro{} partitions the variables into permutation-invariant groups. Second, CNA computes composed contributions to determine the optimal permutation per group. Experiments demonstrate stronger subnetworks produced by \algacro{} than native Matryoshka conversion across architectures. Moreover, \algacro{} provides an informative initialization for MAT, significantly accelerating the convergence and improve the quality of Matryoshka networks.

\small
\bibliographystyle{plainnat}
\bibliography{reference}

@misc{liu2025trainingfreeactivationsparsitylarge,
      title={Training-Free Activation Sparsity in Large Language Models},
      author={James Liu and Pragaash Ponnusamy and Tianle Cai and Han Guo and Yoon Kim and Ben Athiwaratkun},
      year={2025},
      eprint={2408.14690},
      archivePrefix={arXiv},
      primaryClass={cs.CL},
      url={https://arxiv.org/abs/2408.14690},
}

@misc{touvron2023llama,
  title={LLaMA 2: Open Foundation and Fine-Tuned Chat Models},
  author={Hugo Touvron and Thibaut Lavril and Gautier Izacard and Timothy Lacroix and Baptiste Rozière and Naman Goyal and Eric Hambro and Faisal Azhar and Aurelien Rodriguez and Armand Joulin and Edouard Grave and Guillaume Lample},
  year={2023},
  eprint={2307.09288},
  archivePrefix={arXiv},
  primaryClass={cs.CL}
}

@article{zhang2025r,
  title={R-sparse: Rank-aware activation sparsity for efficient llm inference},
  author={Zhang, Zhenyu and Liu, Zechun and Tian, Yuandong and Khaitan, Harshit and Wang, Zhangyang and Li, Steven},
  journal={arXiv preprint arXiv:2504.19449},
  year={2025}
}

@misc{bai2023qwen,
Author = {Jinze Bai and Shuai Bai and Yunfei Chu and Zeyu Cui and Kai Dang and Xiaodong Deng and Yang Fan and Wenbin Ge and Yu Han and Fei Huang and Binyuan Hui and Luo Ji and Mei Li and Junyang Lin and Runji Lin and Dayiheng Liu and Gao Liu and Chengqiang Lu and Keming Lu and Jianxin Ma and Rui Men and Xingzhang Ren and Xuancheng Ren and Chuanqi Tan and Sinan Tan and Jianhong Tu and Peng Wang and Shijie Wang and Wei Wang and Shengguang Wu and Benfeng Xu and Jin Xu and An Yang and Hao Yang and Jian Yang and Shusheng Yang and Yang Yao and Bowen Yu and Hongyi Yuan and Zheng Yuan and Jianwei Zhang and Xingxuan Zhang and Yichang Zhang and Zhenru Zhang and Chang Zhou and Jingren Zhou and Xiaohuan Zhou and Tianhang Zhu},
Title = {Qwen Technical Report},
Year = {2023},
Eprint = {arXiv:2309.16609},
}

@article{achiam2023gpt,
  title={Gpt-4 technical report},
  author={Achiam, Josh and Adler, Steven and Agarwal, Sandhini and Ahmad, Lama and Akkaya, Ilge and Aleman, Florencia Leoni and Almeida, Diogo and Altenschmidt, Janko and Altman, Sam and Anadkat, Shyamal and others},
  journal={arXiv preprint arXiv:2303.08774},
  year={2023}
}

@misc{liu2024trainingfreeactivationsparsitylarge,
      title={Training-Free Activation Sparsity in Large Language Models},
      author={James Liu and Pragaash Ponnusamy and Tianle Cai and Han Guo and Yoon Kim and Ben Athiwaratkun},
      year={2024},
      eprint={2408.14690},
      archivePrefix={arXiv},
      primaryClass={cs.CL},
      url={https://arxiv.org/abs/2408.14690},
}

@misc{lee2024catscontextuallyawarethresholdingsparsity,
      title={CATS: Contextually-Aware Thresholding for Sparsity in Large Language Models},
      author={Donghyun Lee and Je-Yong Lee and Genghan Zhang and Mo Tiwari and Azalia Mirhoseini},
      year={2024},
      eprint={2404.08763},
      archivePrefix={arXiv},
      primaryClass={cs.LG},
      url={https://arxiv.org/abs/2404.08763},
}

@inproceedings{mcauley2015image,
  title={Image-based recommendations on styles and substitutes},
  author={McAuley, Julian and Targett, Christopher and Shi, Qinfeng and Van Den Hengel, Anton},
  booktitle={Proceedings of the 38th International ACM SIGIR Conference on Research and Development in Information Retrieval},
  pages={43--52},
  year={2015}
}

@article{zhang2026diffusion,
  title={Diffusion-GR2: Diffusion Generative Reasoning Re-ranker},
  author={Zhang, Zhuoxuan and Ni, Kangqi and Chen, Yuhang and Liang, Mingfu and Wei, Xiaohan and Pu, Yunchen and Tian, Fei and Sun, Chonglin and Shyu, Frank and Pandey, Sandeep and others},
  journal={arXiv preprint arXiv:2607.01170},
  year={2026}
}

@inproceedings{lin2014microsoft,
  title={Microsoft coco: Common objects in context},
  author={Lin, Tsung-Yi and Maire, Michael and Belongie, Serge and Hays, James and Perona, Pietro and Ramanan, Deva and Doll{\'a}r, Piotr and Zitnick, C Lawrence},
  booktitle={European conference on computer vision},
  pages={740--755},
  year={2014},
  organization={Springer}
}

@article{cho2025PerceptionLM,
  title={PerceptionLM: Open-Access Data and Models for Detailed Visual Understanding},
  author={Jang Hyun Cho and Andrea Madotto and Effrosyni Mavroudi and Triantafyllos Afouras and Tushar Nagarajan and Muhammad Maaz and Yale Song and Tengyu Ma and Shuming Hu and Hanoona Rasheed and Peize Sun and Po-Yao Huang and Daniel Bolya and Suyog Jain and Miguel Martin and Huiyu Wang and Nikhila Ravi and Shashank Jain and Temmy Stark and Shane Moon and Babak Damavandi and Vivian Lee and Andrew Westbury and Salman Khan and Philipp Kr\"{a}henb\"{u}hl and Piotr Doll{\'a}r and Lorenzo Torresani and Kristen Grauman and Christoph Feichtenhofer},
  journal={arXiv},
  year={2025}
}

@misc{ashkboos2024slicegptcompresslargelanguage,
      title={SliceGPT: Compress Large Language Models by Deleting Rows and Columns},
      author={Saleh Ashkboos and Maximilian L. Croci and Marcelo Gennari do Nascimento and Torsten Hoefler and James Hensman},
      year={2024},
      eprint={2401.15024},
      archivePrefix={arXiv},
      primaryClass={cs.LG},
      url={https://arxiv.org/abs/2401.15024},
}

@article{devlin2018bert,
  title={Bert: Pre-training of deep bidirectional transformers for language understanding},
  author={Devlin, Jacob},
  journal={arXiv preprint arXiv:1810.04805},
  year={2018}
}

@article{dubey2024llama,
  title={The llama 3 herd of models},
  author={Dubey, Abhimanyu and Jauhri, Abhinav and Pandey, Abhinav and Kadian, Abhishek and Al-Dahle, Ahmad and Letman, Aiesha and Mathur, Akhil and Schelten, Alan and Yang, Amy and Fan, Angela and others},
  journal={arXiv preprint arXiv:2407.21783},
  year={2024}
}

@misc{eval-harness,
  author       = {Gao, Leo and Tow, Jonathan and Abbasi, Baber and Biderman, Stella and Black, Sid and DiPofi, Anthony and Foster, Charles and Golding, Laurence and Hsu, Jeffrey and Le Noac'h, Alain and Li, Haonan and McDonell, Kyle and Muennighoff, Niklas and Ociepa, Chris and Phang, Jason and Reynolds, Laria and Schoelkopf, Hailey and Skowron, Aviya and Sutawika, Lintang and Tang, Eric and Thite, Anish and Wang, Ben and Wang, Kevin and Zou, Andy},
  title        = {A framework for few-shot language model evaluation},
  month        = 12,
  year         = 2023,
  publisher    = {Zenodo},
  version      = {v0.4.0},
  doi          = {10.5281/zenodo.10256836},
  url          = {https://zenodo.org/records/10256836}
}

@article{chen2023lorashear,
  title={Lorashear: Efficient large language model structured pruning and knowledge recovery},
  author={Chen, Tianyi and Ding, Tianyu and Yadav, Badal and Zharkov, Ilya and Liang, Luming},
  journal={arXiv preprint arXiv:2310.18356},
  year={2023}
}

@article{shazeer2017outrageously,
  title={Outrageously large neural networks: The sparsely-gated mixture-of-experts layer},
  author={Shazeer, Noam and Mirhoseini, Azalia and Maziarz, Krzysztof and Davis, Andy and Le, Quoc and Hinton, Geoffrey and Dean, Jeff},
  journal={arXiv preprint arXiv:1701.06538},
  year={2017}
}

@article{chen2021only,
  title={Only train once: A one-shot neural network training and pruning framework},
  author={Chen, Tianyi and Ji, Bo and Ding, Tianyu and Fang, Biyi and Wang, Guanyi and Zhu, Zhihui and Liang, Luming and Shi, Yixin and Yi, Sheng and Tu, Xiao},
  journal={Advances in Neural Information Processing Systems},
  volume={34},
  pages={19637--19651},
  year={2021}
}

@inproceedings{qu2025automatic,
  title={Automatic joint structured pruning and quantization for efficient neural network training and compression},
  author={Qu, Xiaoyi and Aponte, David and Banbury, Colby and Robinson, Daniel P and Ding, Tianyu and Koishida, Kazuhito and Zharkov, Ilya and Chen, Tianyi},
  booktitle={2025 IEEE/CVF Conference on Computer Vision and Pattern Recognition (CVPR)},
  pages={15234--15244},
  year={2025},
  organization={IEEE}
}

@inproceedings{fang2023depgraph,
  title={Depgraph: Towards any structural pruning},
  author={Fang, Gongfan and Ma, Xinyin and Song, Mingli and Mi, Michael Bi and Wang, Xinchao},
  booktitle={Proceedings of the IEEE/CVF conference on computer vision and pattern recognition},
  pages={16091--16101},
  year={2023}
}

@inproceedings{chen2023otov2,
  title={{OTOv2}: Automatic, Generic, User-Friendly},
  author={Chen, Tianyi and Liang, Luming and Ding, Tianyu and Zhu, Zhihui and Zharkov, Ilya},
  booktitle={International Conference on Learning Representations},
  year={2023},
  url={https://arxiv.org/abs/2303.06862}
}

@article{chen2023otov3,
  title={OTOv3: Automatic Architecture-Agnostic Neural Network Training and Compression from Structured Pruning to Erasing Operators},
  author={Chen, Tianyi and Ding, Tianyu and Zhu, Zhihui and Chen, Zeyu and Wu, HsiangTao and Zharkov, Ilya and Liang, Luming},
  journal={arXiv preprint arXiv:2312.09411},
  year={2023}
}

@inproceedings{zhou2019accelerate,
  title={Accelerate cnn via recursive bayesian pruning},
  author={Zhou, Yuefu and Zhang, Ya and Wang, Yanfeng and Tian, Qi},
  booktitle={Proceedings of the IEEE International Conference on Computer Vision},
  pages={3306--3315},
  year={2019}
}

@inproceedings{deng2009imagenet,
  title={Imagenet: A large-scale hierarchical image database},
  author={Deng, Jia and Dong, Wei and Socher, Richard and Li, Li-Jia and Li, Kai and Fei-Fei, Li},
  booktitle={2009 IEEE conference on computer vision and pattern recognition},
  pages={248--255},
  year={2009},
  organization={Ieee}
}

@inproceedings{he2018amc,
  title={Amc: Automl for model compression and acceleration on mobile devices},
  author={He, Yihui and Lin, Ji and Liu, Zhijian and Wang, Hanrui and Li, Li-Jia and Han, Song},
  booktitle={Proceedings of the European Conference on Computer Vision (ECCV)},
  pages={784--800},
  year={2018}
}

@inproceedings{he2016deep,
	title={Deep residual learning for image recognition},
	author={He, Kaiming and Zhang, Xiangyu and Ren, Shaoqing and Sun, Jian},
	booktitle={Proceedings of the IEEE conference on computer vision and pattern recognition},
	year={2016}
}

@article{simonyan2014very,
	title={Very deep convolutional networks for large-scale image recognition},
	author={Simonyan, Karen and Zisserman, Andrew},
	journal={arXiv preprint arXiv:1409.1556},
	year={2014}
}

@article{Krizhevsky09,
  title={Learning multiple layers of features from tiny images},
  author={Krizhevsky, A. and Hinton, G.},
  journal={Master's thesis, Department of Computer Science, University of Toronto},
  year={2009},
  publisher={Citeseer}
}

@article{li2016pruning,
  title={Pruning filters for efficient convnets},
  author={Li, Hao and Kadav, Asim and Durdanovic, Igor and Samet, Hanan and Graf, Hans Peter},
  journal={arXiv preprint arXiv:1608.08710},
  year={2016}
}

@inproceedings{luo2017thinet,
  title={Thinet: A filter level pruning method for deep neural network compression},
  author={Luo, Jian-Hao and Wu, Jianxin and Lin, Weiyao},
  booktitle={Proceedings of the IEEE international conference on computer vision},
  pages={5058--5066},
  year={2017}
}

@article{lin2019toward,
  title={Toward compact convnets via structure-sparsity regularized filter pruning},
  author={Lin, Shaohui and Ji, Rongrong and Li, Yuchao and Deng, Cheng and Li, Xuelong},
  journal={IEEE transactions on neural networks and learning systems},
  volume={31},
  number={2},
  pages={574--588},
  year={2019},
  publisher={IEEE}
}

@article{rajpurkar2016squad,
  title={Squad: 100,000+ questions for machine comprehension of text},
  author={Rajpurkar, Pranav and Zhang, Jian and Lopyrev, Konstantin and Liang, Percy},
  journal={arXiv preprint arXiv:1606.05250},
  year={2016}
}

@inproceedings{nangia-etal-2020-crows,
    title = "{C}row{S}-Pairs: A Challenge Dataset for Measuring Social Biases in Masked Language Models",
    author = "Nangia, Nikita  and
      Vania, Clara  and
      Bhalerao, Rasika  and
      Bowman, Samuel R.",
    editor = "Webber, Bonnie  and
      Cohn, Trevor  and
      He, Yulan  and
      Liu, Yang",
    booktitle = "Proceedings of the 2020 Conference on Empirical Methods in Natural Language Processing ({EMNLP})",
    month = nov,
    year = "2020",
    address = "Online",
    publisher = "Association for Computational Linguistics",
    url = "https://aclanthology.org/2020.emnlp-main.154/",
    doi = "10.18653/v1/2020.emnlp-main.154",
    pages = "1953--1967"
}

@article{wen2016learning,
  title={Learning structured sparsity in deep neural networks},
  author={Wen, Wei and Wu, Chunpeng and Wang, Yandan and Chen, Yiran and Li, Hai},
  journal={arXiv preprint arXiv:1608.03665},
  year={2016}
}

@article{fedus2022switch,
  title={Switch transformers: Scaling to trillion parameter models with simple and efficient sparsity},
  author={Fedus, William and Zoph, Barret and Shazeer, Noam},
  journal={Journal of Machine Learning Research},
  volume={23},
  number={120},
  pages={1--39},
  year={2022}
}

@inproceedings{chen2026wina,
  title={{WINA}: Weight Informed Neuron Activation for Accelerating Large Language Model Inference},
  author={Sihan Chen and Dan Zhao and Jongwoo Ko and Colby Banbury and Huiping Zhuang and Luming Liang and Pashmina Cameron and Tianyi Chen},
  booktitle={International Conference on Learning Representations},
  year={2026}
}

@inproceedings{kusupati2022matryoshka,
  title={Matryoshka Representation Learning},
  author={Kusupati, Aditya and Bhatt, Gantavya and Rege, Aniket and Wallingford, Matthew and Sinha, Aditya and Ramanujan, Vivek and Howard-Snyder, William and Chen, Kaifeng and Kakade, Sham and Jain, Prateek and Farhadi, Ali},
  booktitle={Advances in Neural Information Processing Systems},
  year={2022},
  url={https://arxiv.org/abs/2205.13147}
}

@inproceedings{devvrit2024matformer,
  title={{MatFormer}: Nested Transformer for Elastic Inference},
  author={Devvrit and Kudugunta, Sneha and Kusupati, Aditya and Dettmers, Tim and Chen, Kaifeng and Dhillon, Inderjit and Tsvetkov, Yulia and Hajishirzi, Hannaneh and Kakade, Sham and Farhadi, Ali and Jain, Prateek},
  booktitle={Advances in Neural Information Processing Systems},
  year={2024},
  url={https://arxiv.org/abs/2310.07707}
}

@inproceedings{cai2025llamaflex,
  title={{LLaMaFlex}: Many-in-one {LLMs} via Generalized Pruning and Weight Sharing},
  author={Cai, Ruisi and Muralidharan, Saurav and Yin, Hongxu and Wang, Zhangyang and Kautz, Jan and Molchanov, Pavlo},
  booktitle={International Conference on Learning Representations},
  year={2025},
  url={https://openreview.net/forum?id=AyC4uxx2HW}
}

@article{shukla2024matmamba,
  title={{MatMamba}: A Matryoshka State Space Model},
  author={Shukla, Abhinav and Vemprala, Sai and Kusupati, Aditya and Kapoor, Ashish},
  journal={arXiv preprint arXiv:2410.06718},
  year={2024},
  url={https://arxiv.org/abs/2410.06718}
}

@misc{gemma_3n_2025,
  title={{Gemma 3n}},
  author={{Gemma Team}},
  year={2025},
  howpublished={Google DeepMind},
  url={https://ai.google.dev/gemma/docs/gemma-3n}
}

@unpublished{anonymousMatMLA,
  title={{MatMLA}: Matryoshka Multi-Head Latent Attention},
  author={{Anonymous Authors}},
  year={n.d.},
  note={Unpublished manuscript}
}

\end{document}